\documentclass[letterpaper]{article} 
\usepackage{aaai2027}  
\usepackage[hyphens]{url}  
\usepackage{graphicx} 
\usepackage{natbib}  
\usepackage{caption} 
\usepackage{algorithm}
\usepackage{algorithmic}

\usepackage{newfloat}
\usepackage{listings}
\DeclareCaptionStyle{ruled}{labelfont=normalfont,labelsep=colon,strut=off} 
\floatstyle{ruled}
\newfloat{listing}{tb}{lst}{}
\floatname{listing}{Listing}

\usepackage{booktabs}

\usepackage{amssymb}
\usepackage{amsmath}

\title{When Controls Collide: Conflict-Aware Timestep Scheduling for Multi-Condition Text-to-Image Generation}
\author{
    Xingru Lai\textsuperscript{\rm 1},
    Jingchao Wang\textsuperscript{\rm 2},
    Sidan Pu\textsuperscript{\rm 1},
    Fangnan Lin\textsuperscript{\rm 1},
    Jiahao Yang\textsuperscript{\rm 3},
    Chaoqun Wang\textsuperscript{\rm 1}\corresponding
}
\affiliations{
    \textsuperscript{\rm 1}School of Artificial Intelligence, South China Normal University, Guangzhou 510665, China\\
    \textsuperscript{\rm 2}School of Computer Science, Peking University, Beijing 100871, China\\
    \textsuperscript{\rm 3}Faculty of Arts and Sciences, Beijing Normal University, Zhuhai 519087, China\\

    xingrulai@m.scnu.edu.cn,
    ethanwangjc@163.com,
    sidanpu@m.scnu.edu.cn,
    fernandlin@163.com,
    202621079157@mail.bnu.edu.cn,
    cqwang96@gmail.com
}

\defcitealias{zhao2023unicontrolnet}{NeurIPS~2023}
\defcitealias{hu2023cocktail}{NeurIPS~2023}
\defcitealias{sun2024anycontrol}{ECCV~2024}
\defcitealias{zhang2023adding}{ICCV~2023}
\defcitealias{mou2024t2i}{AAAI~2024}
\defcitealias{nair2024maxfusion}{ECCV~2024}
\defcitealias{liu2026crosscontrolnet}{ICLR~2026}
\defcitealias{wan2026mixdiffusion}{arXiv~2026}

\begin{document}

\maketitle

\begin{abstract}
Multi-condition text-to-image generation commonly combines
multiple pretrained control branches by summing their outputs with fixed scales throughout denoising. This composition
implicitly treats branch effects as independently additive,
although all branches perturb the same evolving
latent trajectory. Consequently, controls that are individually effective may interfere when combined, with the severity of this interference
varying across denoising timesteps.
We study this phenomenon by formulating multi-branch denoising as a controlled dynamical system and show that branch effects are additive only to first order, while deviations from additive composition arise from higher-order cross-branch interactions.
Building on this insight, we propose ComSched, a training-free framework for conflict-aware scheduling of multi-branch composition across denoising timesteps. ComSched utilizes a normalized Lie-bracket-inspired diagnostic to profile pairwise branch interactions and then optimizes timestep-dependent branch scales to suppress potentially harmful co-activation at high-conflict steps. The optimization keeps the total control scale of each branch
unchanged from fixed-weight composition, ensuring a controlled
comparison. Each schedule is calibrated once for a given combination of condition types and can be reused for new inputs without retraining or additional test-time model evaluations. 
Experiments with depth, pose, segmentation, and edge controls
show that ComSched improves both joint structural fidelity and generation quality.
Code is available at \url{https://github.com/Stella-Ru/ComSched}.
\end{abstract}


\begin{figure}[!t]
\centering
\includegraphics[width=\columnwidth]{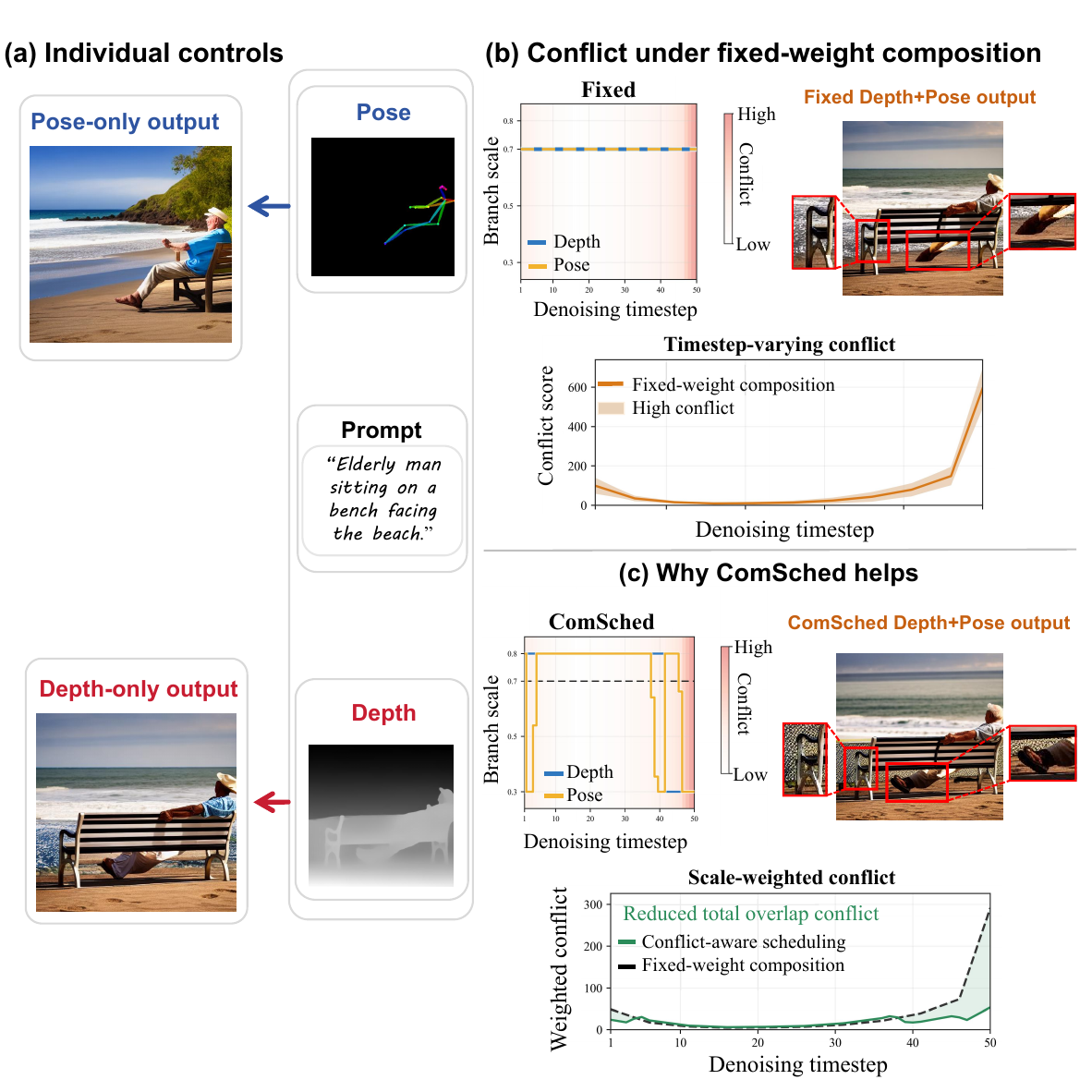}
\caption{
Motivation for ComSched.
(a) Depth and pose controls are individually effective.
(b) Fixed-weight composition keeps both branches active, so locally incompatible constraints
interfere along the shared latent trajectory, while interaction strength varies across denoising steps.
(c) ComSched redistributes branch scales over time, reducing co-activation at high-conflict steps while keeping the
total control scale of each branch unchanged.
}
\label{fig:motivation}
\end{figure}

\section{Introduction}
Text-to-image diffusion models~\cite{rombach2022high}
have become a dominant paradigm for controllable visual synthesis. With control branches such as
ControlNet~\cite{zhang2023adding} attached to a frozen
backbone, generation can follow dense spatial signals including
depth maps~\cite{ranftl2020towards}, human pose
skeletons~\cite{cao2021openpose}, segmentation masks~\cite{lin2014coco}, and edge maps~\cite{canny1986computational},
without retraining the base model.

Practical generation often requires satisfying multiple spatial conditions simultaneously.
The prevailing strategy is additive composition: each condition is processed by a separate pretrained control branch, and the branch outputs are summed with fixed
scalar weights at every denoising step.
This additive strategy is commonly used in both multi-ControlNet
composition and combinations of multiple
T2I-Adapters~\cite{mou2024t2i}.

A key limitation of fixed-weight composition is that branch
scales cannot adapt across denoising timesteps. Although branch outputs are summed at each denoising step, their
effects are not independent over the full trajectory because every
joint update changes the shared latent used by all branches at
subsequent steps. Among these interactions, we use \emph{inter-branch conflict}
to denote harmful cross-branch interactions that degrade simultaneous
adherence to the active spatial conditions. Under fixed-weight
composition, mitigating conflict by lowering a branch scale
necessarily attenuates that branch throughout denoising, including
timesteps where its control remains beneficial.
Figure~\ref{fig:motivation} illustrates this limitation and
motivates timestep-dependent coordination.

We analyze this failure mode by viewing the shared denoising
trajectory under multiple control branches as a controlled dynamical
system. This formulation enables us to compare the trajectory produced
by jointly activating several branches with the combined effects of
activating them individually. Their discrepancy defines the
composition residual. A local perturbation analysis shows that branch
effects are additive at first order, whereas the composition residual begins at second order, where
cross-branch interactions emerge. 

To make this analysis actionable, we propose ComSched, a
training-free conflict-aware scheduling framework for frozen
pretrained control branches. ComSched constructs a normalized
finite-difference diagnostic from the antisymmetric
cross-directional structure of the local Lie bracket to estimate
pairwise interaction profiles across denoising timesteps.
Because these profiles vary across condition pairs and denoising
timesteps, ComSched optimizes a timestep-dependent schedule of
branch scales for each condition-type combination. The resulting
schedule reduces branch co-activation at high-conflict timesteps
while keeping each branch's mean scale equal to its corresponding
constant scale in fixed-weight composition. Each schedule is
optimized once offline and reused for all images with the same
condition types, without additional test-time model evaluations.

Experiments on a U-Net-based diffusion backbone show that
ComSched improves joint structural fidelity and FID over
fixed-weight composition across all evaluated multi-condition
settings and further generalizes
to the DiT-based FLUX pipeline. Our contributions are
threefold:
\begin{itemize}
\item We analyze multi-condition generation through a
controlled-dynamics view, linking branch conflict to
order-dependent interactions and showing that conflict varies
across condition pairs and denoising timesteps.
\item We propose ComSched, a training-free framework that converts fixed branch scales into conflict-aware timestep-dependent schedules, guided by a conflict diagnostic and subject to a matched mean-scale
constraint.
\item Experiments across U-Net- and DiT-based backbones demonstrate
improved multi-condition structural fidelity over the
compared methods, including settings with up to four active
branches.
\end{itemize}

\section{Related Work}

\subsection{Conditional Control for Frozen Diffusion Backbones}

Spatial control is commonly added to pretrained diffusion
backbones~\cite{rombach2022high,podell2024sdxl}. ControlNet~\cite{zhang2023adding} introduces a trainable control branch that injects spatial features into a frozen backbone, while T2I-Adapter~\cite{mou2024t2i} uses adapters for frozen-backbone control. Subsequent studies improve condition
consistency, adapt pretrained controls across diffusion backbones, or enable training-free spatial guidance
~\cite{li2024controlnetpp,lin2024ctrladapter,mo2024freecontrol}.
Recent work extends control to unified and DiT-based architectures
~\cite{duan2025unicadapter,tan2025ominicontrol,zhang2025easycontrol,liu2026gated}. These methods primarily
focus on controller design, condition injection, or backbone
transfer. In contrast, we study interactions among multiple frozen control branches and coordinate their scales across denoising
steps.

\subsection{Multi-Condition Image Generation}
Multi-condition generation has been addressed through unified
architectures and adaptive control.
Uni-ControlNet~\cite{zhao2023unicontrolnet},
AnyControl~\cite{sun2024anycontrol}, and
UniCombine~\cite{wang2025unicombine} support
combinations of multiple conditions, while
MixDiffusion~\cite{wan2026mixdiffusion} performs training-free
composition by integrating the noise predictions of
pretrained uni-condition diffusion models, and DynamicControl~\cite{he2024dynamiccontrol} explores adaptive condition selection. Subsequent work improves condition decoupling and modularity
~\cite{yang2025dccontrolnet,xie2025divcontrol},
explores training-free feature fusion and learned multi-branch
compatibility~\cite{liu2026crosscontrolnet,sun2025minimalimpact},
and studies local or timestep-aware condition injection and
efficient multi-condition attention
~\cite{pan2025pixelponder,hao2026temporal,zhou2026rethinking}.
Training-free approaches also formulate dynamic scheduling of
semantic and preference-alignment objectives during inference
~\cite{xie2025dymo}. ComSched instead introduces no learned fusion or routing
module. It estimates pairwise conflict profiles among frozen control branches and converts fixed scales into reusable
timestep-dependent schedules.

\section{Analysis of Multi-Branch Composition Residual}

To characterize how multi-branch composition departs from the additive superposition of individual branch effects, we model reverse
denoising as a controlled dynamical system. The analysis proceeds in three
steps. First, we derive a local expansion of the controlled trajectory and show that branch effects are additive at first order
(Section~\ref{sec:first_order}). Second, after defining the composition residual, we characterize its
second-order structure and identify a branch-mediated component whose
local antisymmetric directional structure motivates the practical
interaction diagnostic used for scheduling
(Section~\ref{sec:second_order}). Finally,
we explain why
fixed weights cannot adapt to interaction patterns that vary across denoising timesteps, motivating timestep-dependent scheduling.

\subsection{Multi-Branch Dynamics and First-Order Superposition}
\label{sec:first_order}

In multi-condition generation, multiple control branches act on the
same evolving latent state. A perturbation introduced by one branch
therefore changes the latent states used by all branches at
subsequent timesteps. We model this coupled evolution as a
controlled dynamical system.

Let $t\in[0,T]$ denote continuous time along the reverse-denoising
trajectory, oriented from the initial noisy latent at $t=0$ to the
final latent at $t=T$.
Let $x_t\in\mathbb{R}^d$ be the latent state
and let $p$ be the text prompt. A frozen backbone defines the base denoising
field $f_\theta(x_t,t;p)$. Given $K$ control branches with spatial conditions
$\{c_k\}_{k=1}^K$, each ControlNet produces multi-scale
residuals for U-Net injection. We denote branch $k$'s
effective denoising-field perturbation by $g_k(x_t,t;c_k)$,
measured by the change in CFG-guided noise prediction when
only that branch is activated at unit scale. For an active branch set
$\mathcal{A}\subseteq\{1,\ldots,K\}$, let
$x_t^{(\mathcal{A};\varepsilon)}$ denote the solution trajectory
governed by:
\begin{equation}
\frac{d x_t^{(\mathcal{A};\varepsilon)}}{dt}
= f_\theta\big(x_t^{(\mathcal{A};\varepsilon)},t;p\big)
+ \varepsilon \sum_{k\in\mathcal{A}} \alpha_k(t)\, g_k\big(x_t^{(\mathcal{A};\varepsilon)},t;c_k\big),
\label{eq:controlled_diffusion}
\end{equation}
with
$x_0^{(\mathcal{A};\varepsilon)}=x_{\mathrm{init}}$,
where $x_{\mathrm{init}}$ is the initial noisy latent. The coefficient $\alpha_k(t)\geq 0$ is the scale assigned to branch
$k$ at time $t$, while fixed-weight composition corresponds to
$\alpha_k(t)\equiv\bar{\lambda}_k$, where $\bar{\lambda}_k$ is the baseline scale. The scalar $\varepsilon$ is used only for analysis:
$\varepsilon=1$ recovers the controlled dynamics, whereas
$\varepsilon=0$ disables all control branches.

Let $\bar{x}_t=x_t^{(\mathcal{A};0)}$ denote the base trajectory
obtained when all control branches are disabled. Because all control
terms vanish at $\varepsilon=0$, this trajectory is independent of
$\mathcal{A}$. Assuming that the trajectory depends smoothly on
$\varepsilon$, define
$\eta_t^{(\mathcal{A})}
=\left.\partial_\varepsilon
x_t^{(\mathcal{A};\varepsilon)}\right|_{\varepsilon=0}$,
which measures the rate of change of the latent trajectory
as the auxiliary scale applied to the branches in $\mathcal{A}$
increases from zero. For a singleton branch, we write
$\eta_t^{(k)}\equiv\eta_t^{(\{k\})}$.
A Taylor expansion in $\varepsilon$ gives:
\[
x_t^{(\mathcal{A};\varepsilon)}-\bar{x}_t
=
\varepsilon\eta_t^{(\mathcal{A})}+O(\varepsilon^2).
\]

Differentiating Eq.~\eqref{eq:controlled_diffusion} with respect to
$\varepsilon$ at $\varepsilon=0$ yields a linear variational
equation whose forcing term is the sum of the individual branch
contributions. The sum of the corresponding individual branch responses satisfies the same variational equation and initial condition.
By uniqueness of solutions to this initial-value problem,
\begin{equation}
\eta_t^{(\mathcal{A})}
=
\sum_{k\in\mathcal{A}}\eta_t^{(k)} .
\label{eq:first_order_additivity}
\end{equation}
Thus, to first order, the trajectory deviation under jointly active
branches equals the sum of the deviations induced by the individual
branches. Any departure from additive superposition therefore begins
at $O(\varepsilon^2)$. The full variational derivation is provided in
Appendix~\ref{app:first_order_derivation}.

\begin{figure*}[t]
\centering
\includegraphics[width=\textwidth]{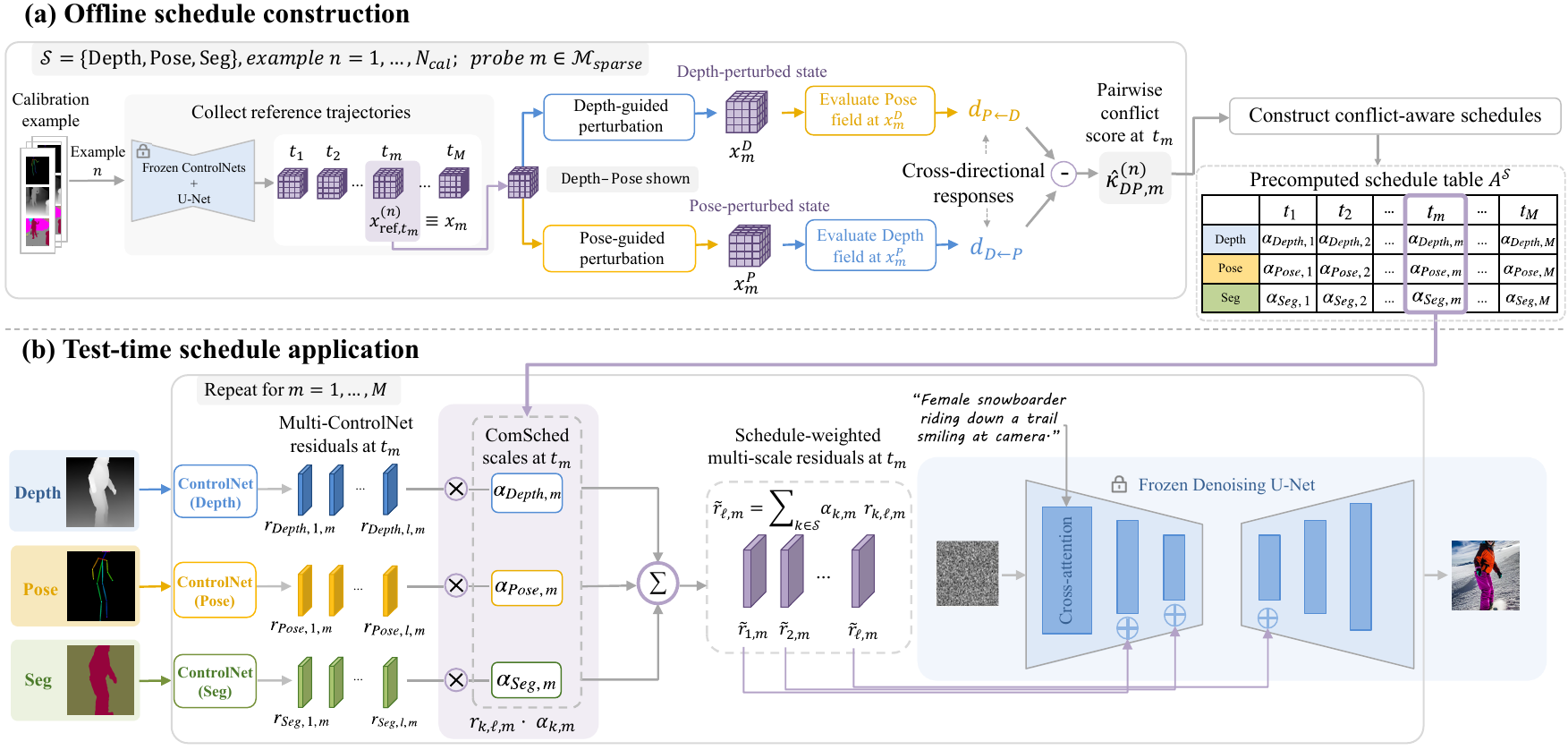}
\caption{
Overview of ComSched.
(a) For each condition-type set $\mathcal S$, fixed-weight joint
denoising produces one reference trajectory per calibration
example. Unit-scale branch-isolated probes at sampled reference
states yield sparse pairwise interaction scores, which are
interpolated into profiles, averaged across calibration examples, and used in
constrained optimization to construct the reusable schedule
$\mathbf A^{\mathcal S}$.
(b) At denoising step $t_m$, each pretrained ControlNet produces
multi-scale residuals. ComSched retrieves the timestep-dependent
scale $\alpha_{k,m}$ from the precomputed schedule, scales each
branch's residuals, sums them at corresponding levels, and injects the results
into the frozen denoising U-Net.
}
\label{fig:comsched_overview}
\end{figure*}

\subsection{Cross-Branch Interaction and Scheduling Implications}
\label{sec:second_order}

The first-order result shows that multi-branch effects are
additive only to linear order. For two branches $i$ and $j$, Eq.~\eqref{eq:first_order_additivity} implies that the joint trajectory deviation and the sum of the two individual branch deviations share the same first-order term $\varepsilon(\eta_T^{(i)}+\eta_T^{(j)})$. To isolate the departure from this additive relation, we define the
composition residual as the joint deviation minus the two individual
branch deviations:
\begin{alignat}{1}
\Delta_T^{(ij)}(\varepsilon)
&= \bigl(x_T^{(\{i,j\};\varepsilon)}-\bar{x}_T\bigr) \notag \\
&\quad - \bigl(x_T^{(\{i\};\varepsilon)}-\bar{x}_T\bigr)
- \bigl(x_T^{(\{j\};\varepsilon)}-\bar{x}_T\bigr).
\label{eq:composition_error}
\end{alignat}
Subtracting $\bar{x}_T$ from each trajectory removes its
zeroth-order base component, while
Eq.~\eqref{eq:first_order_additivity} ensures that the remaining
first-order terms cancel. Hence,
$\Delta_T^{(ij)}(\varepsilon)=O(\varepsilon^2)$.

Expanding the solution trajectories governed by
Eq.~\eqref{eq:controlled_diffusion} to second order in
$\varepsilon$ and substituting the resulting expansions into
Eq.~\eqref{eq:composition_error} yields:
\begin{equation}
  \Delta_T^{(ij)}(\varepsilon)
  =
  \varepsilon^2
  \bigl(
  \Delta_{T,\mathrm{br}}^{(ij)}
  +
  \Delta_{T,\mathrm{curv}}^{(ij)}
  \bigr)
  +
  O(\varepsilon^3),
  \label{eq:second_order_structure}
\end{equation}
where $\Delta_{T,\mathrm{br}}^{(ij)}$ denotes the branch-mediated
component: a perturbation introduced by one branch propagates along
the shared trajectory and alters the response of the other branch at
a later time. This component is nonlocal across denoising time
and is weighted by products of the corresponding branch scales.
The term $\Delta_{T,\mathrm{curv}}^{(ij)}$ denotes the
backbone-curvature component arising from the nonlinear dependence
of the backbone field on the latent state. The complete derivation
is provided in Appendix~\ref{app:second_order_derivation}.

Because the exact branch-mediated component couples perturbations
across different denoising times, it is not directly suitable as a
per-timestep scheduling signal. We therefore examine the local
directional responses at a fixed time $s$. Let
$g_{k,s}(\cdot)\equiv g_k(\cdot,s;c_k)$,
$u_{k,s}=g_{k,s}(\bar{x}_s)$, and
$G_{k,s}=D_x g_{k,s}(\bar{x}_s)$, where $D_x$ denotes the
Jacobian with respect to the latent state. The two directional
sensitivities are $G_{j,s}u_{i,s}$ and $G_{i,s}u_{j,s}$.
Their antisymmetric difference defines the frozen-time Lie bracket:
\begin{equation}
  [g_{i,s},g_{j,s}](\bar{x}_s)
  =
  G_{j,s}u_{i,s}
  -
  G_{i,s}u_{j,s}.
  \label{eq:local_branch_bracket}
\end{equation}
This frozen-time Lie bracket isolates a non-commutative,
order-dependent component of local pairwise interaction. Because this interaction structure varies over denoising time,
fixed scales cannot selectively reduce co-activation at
high-interaction times without also weakening the branches at
other times.
ComSched leverages the bracket's antisymmetric cross-directional structure
to construct a normalized finite-difference diagnostic, rather than
evaluating the bracket directly. We use harmful conflict to describe cross-branch interactions
for which suppressing the corresponding branches' co-activation
improves joint condition adherence. Further derivations are provided
in Appendix~\ref{app:lie}.

\section{Methodology}
\label{sec:method}

The analysis above motivates coordinating control branches across
denoising timesteps. We propose
ComSched, a training-free framework that estimates
pairwise interaction profiles and optimizes timestep-dependent branch scales while preserving each branch's mean
scale. For each condition-type set, the schedule is computed once and
reused during inference.
Figure~\ref{fig:comsched_overview} presents the overall pipeline.

\subsection{Pairwise Interaction Estimation}
\label{sec:estimation}

To construct the schedule, ComSched estimates a timestep-dependent
interaction profile for each branch pair. Direct evaluation of Eq.~\eqref{eq:local_branch_bracket} would require
differentiating the full classifier-free guidance (CFG) denoiser with
respect to the latent state for every sampled trajectory state and
branch pair. To avoid constructing
automatic-differentiation graphs, we approximate the bracket's
antisymmetric cross-directional structure using normalized forward
finite differences.

For a
condition-type set $\mathcal{S}$, such as Depth$+$Pose or
Depth$+$Pose$+$Seg, the calibration set
$\mathcal{D}_{\mathrm{cal}}^{\mathcal{S}}$ contains
$N_{\mathrm{cal}}$ prompts and their corresponding condition maps.
For each example $n$, we run the fixed-weight multi-branch pipeline
for $M$ denoising steps using the baseline scales
$\{\bar{\lambda}_k\}$ and record the reference trajectory
$\{x_{\mathrm{ref},t_m}^{(n)}\}_{m=1}^{M}$. The analysis around the branch-free trajectory reveals the local
cross-directional interaction structure that motivates our
diagnostic. During calibration, ComSched constructs the
operational proxy at reference states generated under fixed-weight
composition.

At timestep $t_m$, we define the effective field of branch
$k\in\mathcal{S}$ as the change in the CFG-guided noise prediction
induced by activating only its condition-specific ControlNet
$\mathrm{CN}_k$ at unit scale:
\begin{equation}
\begin{aligned}
g_{k,m}^{(n)}(x)
=
&\ \epsilon_\theta^{\mathrm{CFG}}
\bigl(x,t_m,p^{(n)};
\mathrm{CN}_k(c_k^{(n)})\bigr)
\\
&-
\epsilon_\theta^{\mathrm{CFG}}
\bigl(x,t_m,p^{(n)};\varnothing\bigr),
\end{aligned}
\label{eq:effective_branch_field}
\end{equation}
where $\epsilon_\theta^{\mathrm{CFG}}$ denotes the CFG-guided
noise prediction, and $\varnothing$ indicates that all control
branches are disabled. The baseline scales determine the
reference trajectory, whereas
Eq.~\eqref{eq:effective_branch_field} isolates the unit-scale
contribution of branch $k$.

For readability, let
$x_m^{(n)}=x_{\mathrm{ref},t_m}^{(n)}$ and
$v_{k,m}^{(n)}=g_{k,m}^{(n)}(x_m^{(n)})$.
We normalize each perturbation direction to the norm of the current
latent and estimate the corresponding directional response as:
\begin{equation}
\begin{aligned}
\widetilde{v}_{k,m}^{(n)}
&=
\frac{v_{k,m}^{(n)}}
{\left\|v_{k,m}^{(n)}\right\|_2}
\left\|x_m^{(n)}\right\|_2,
\\
d_{j\leftarrow i,m}^{(n)}
&=
\frac{
g_{j,m}^{(n)}
\bigl(x_m^{(n)}
+h_{\mathrm{fd}}\widetilde{v}_{i,m}^{(n)}\bigr)
-
g_{j,m}^{(n)}\bigl(x_m^{(n)}\bigr)
}{
h_{\mathrm{fd}}
},
\end{aligned}
\label{eq:directional_fd}
\end{equation}
where $h_{\mathrm{fd}}>0$ is the finite-difference step size.
For small $h_{\mathrm{fd}}$,
$d_{j\leftarrow i,m}^{(n)}$ approximates the directional derivative
of $g_{j,m}^{(n)}$ at $x_m^{(n)}$ along
$\widetilde{v}_{i,m}^{(n)}$.

The pairwise interaction diagnostic is:
\begin{equation}
\widehat{\kappa}_{ij,m}^{(n)}
=
\frac{
\left\|
d_{j\leftarrow i,m}^{(n)}
-
d_{i\leftarrow j,m}^{(n)}
\right\|_2
}{
\left\|v_{i,m}^{(n)}\right\|_2
\left\|v_{j,m}^{(n)}\right\|_2
+\delta
},
\label{eq:kappa_proxy}
\end{equation}
where $\delta>0$ ensures numerical stability. The antisymmetric
difference retains the cross-directional structure motivated by the
frozen-time Lie bracket, and
its normalized magnitude quantifies the strength of the
corresponding order-dependent interaction at timestep $t_m$. Direction normalization makes the
finite-difference perturbations comparable across branches and
timesteps. Because the normalized directions differ from the raw
branch fields, Eq.~\eqref{eq:kappa_proxy} is an operational proxy
rather than a direct evaluation of
Eq.~\eqref{eq:local_branch_bracket}.

For computational efficiency, each per-example diagnostic sequence
is evaluated at a sparse set of denoising steps and linearly
interpolated to all $M$ steps. Averaging the interpolated sequences
gives
$\bar{\kappa}_{ij,m}
=N_{\mathrm{cal}}^{-1}\sum_{n=1}^{N_{\mathrm{cal}}}
\widehat{\kappa}_{ij,m}^{(n)}$,
which forms the interaction profile used for schedule optimization.

\subsection{Schedule Optimization and Inference}
\label{sec:optimization}
Given the calibration-averaged interaction profiles
$\{\bar{\kappa}_{ij,m}\}$, ComSched optimizes the timestep-dependent
branch scales $\{\alpha_{k,m}\}$ to reduce pairwise co-activation at
high-conflict timesteps, while encouraging temporal smoothness and
preserving the mean scale of each branch:
\begin{equation}
\begin{aligned}
\min_{\{\alpha_{k,m}\}}\quad
&\sum_{m=1}^{M}
  \sum_{\substack{i<j\\i,j\in\mathcal{S}}}
  \alpha_{i,m}\alpha_{j,m}\bar{\kappa}_{ij,m}
\\
&+\gamma\sum_{k\in\mathcal{S}}\sum_{m=2}^{M}
  (\alpha_{k,m}-\alpha_{k,m-1})^2
\\[-1mm]
\text{s.t.}\quad
&\sum_{m=1}^{M}\alpha_{k,m}=M\bar{\lambda}_k,
\quad k\in\mathcal{S},
\\[-1mm]
&\alpha_{\min}\leq\alpha_{k,m}\leq\alpha_k^{\max},
\quad k\in\mathcal{S},\;m=1,\ldots,M.
\end{aligned}
\label{eq:schedule_objective}
\end{equation}
The first term penalizes pairwise co-activation in proportion to the
estimated interaction score $\bar{\kappa}_{ij,m}$. The second term, weighted by
$\gamma\geq0$, discourages abrupt changes between adjacent
timesteps. The equality constraint matches the mean scale of each
branch to the corresponding fixed baseline, while
$\alpha_{\min}$ and $\alpha_k^{\max}$ prevent complete deactivation
and excessive amplification. 

We solve Eq.~\eqref{eq:schedule_objective} offline using
sequential least-squares programming (SLSQP) under the equality
and box constraints. For Depth$+$Pose, we use block-coordinate updates over complete
branch schedules, whereas the generic multi-condition implementation
jointly optimizes all branch schedules. Both variants optimize the same objective under the same constraints.
Solver configurations are provided in
Appendix~\ref{app:optimization_details}.

For each condition-type set $\mathcal{S}$, the solution defines the
schedule table
$\mathbf{A}^{\mathcal{S}}
=\{\alpha_{k,m}\}_{k\in\mathcal{S},\,m=1}^{M}$.
During inference, the fixed branch-scale vector
$[\bar{\lambda}_k]_{k\in\mathcal{S}}$ is replaced at timestep
$t_m$ by the timestep-specific scale vector
$[\alpha_{k,m}]_{k\in\mathcal{S}}$, while all other pipeline
components remain unchanged.

The resulting schedule is shared by all images with
the same condition-type set, so ComSched requires neither retraining
nor additional network evaluations at test time. The complete
procedure is provided in
Appendix~\ref{app:comsched_algorithm}.

\section{Experiments}
\label{sec:experiment}

\begin{table*}[t]
\centering
\small
\setlength{\tabcolsep}{2.5pt}
\begin{tabular}{lc|ccc|ccc|cccc}
\toprule
&
&
\multicolumn{3}{c|}{Depth$+$Pose}
&
\multicolumn{3}{c|}{Pose$+$Seg}
&
\multicolumn{4}{c}{Depth$+$Pose$+$Seg}
\\
Method
& Training-free
& Depth$\downarrow$ & Pose AP$\uparrow$ & FID$\downarrow$
& mIoU$\uparrow$ & Pose AP$\uparrow$ & FID$\downarrow$
& Depth$\downarrow$ & mIoU$\uparrow$ & Pose AP$\uparrow$
& FID$\downarrow$
\\
\midrule

Uni-ControlNet~\citepalias{zhao2023unicontrolnet}
& $\times$
& 35.86 & 0.101 & 104.35
& 0.111 & 0.026 & 109.08
& 36.90 & 0.145 & 0.087 & 105.19
\\

Cocktail~\citepalias{hu2023cocktail}
& $\times$
& -- & -- & --
& 0.092 & 0.028 & 129.46
& -- & -- & -- & --
\\

AnyControl~\citepalias{sun2024anycontrol}
& $\times$
& \textbf{33.52} & 0.142 & 103.17
& 0.139 & 0.063 & 106.18
& 36.41 & 0.162 & 0.130 & 104.29
\\

\midrule

Multi-ControlNet~\citepalias{zhang2023adding}
& \checkmark
& 35.14 & 0.227 & \underline{97.06}
& \underline{0.163} & 0.129 & 104.12
& \underline{32.52} & \textbf{0.210}
& \underline{0.234} & \underline{96.20}
\\

Multi-Adapter~\citepalias{mou2024t2i}
& \checkmark
& 36.67 & \underline{0.287} & 106.47
& 0.106 & \underline{0.216} & 129.77
& 42.98 & 0.120 & 0.207 & 144.65
\\

MaxFusion~\citepalias{nair2024maxfusion}
& \checkmark
& 40.20 & 0.175 & 99.97
& 0.153 & 0.121 & 103.89
& -- & -- & -- & --
\\

Cross-ControlNet~\citepalias{liu2026crosscontrolnet}
& \checkmark
& 36.10 & 0.281 & 97.11
& 0.149 & \textbf{0.241} & \textbf{102.63}
& -- & -- & -- & --
\\

MixDiffusion~\citepalias{wan2026mixdiffusion}
& \checkmark
& 35.95 & \textbf{0.314} & 118.33
& -- & -- & --
& -- & -- & -- & --
\\

\midrule

ComSched (Ours)
& \checkmark
& \underline{33.64} & 0.238 & \textbf{96.16}
& \textbf{0.169} & 0.149 & \underline{103.32}
& \textbf{32.41} & \underline{0.208}
& \textbf{0.248} & \textbf{95.81}
\\

\bottomrule
\end{tabular}

\caption{
Quantitative comparison across condition settings.
$\uparrow$ indicates higher is better, and $\downarrow$
indicates lower is better. Best and second-best results are
shown in bold and underlined, respectively.
}
\label{tab:main}
\end{table*}

\begin{figure*}[t]
\centering
\includegraphics[width=0.95\textwidth]{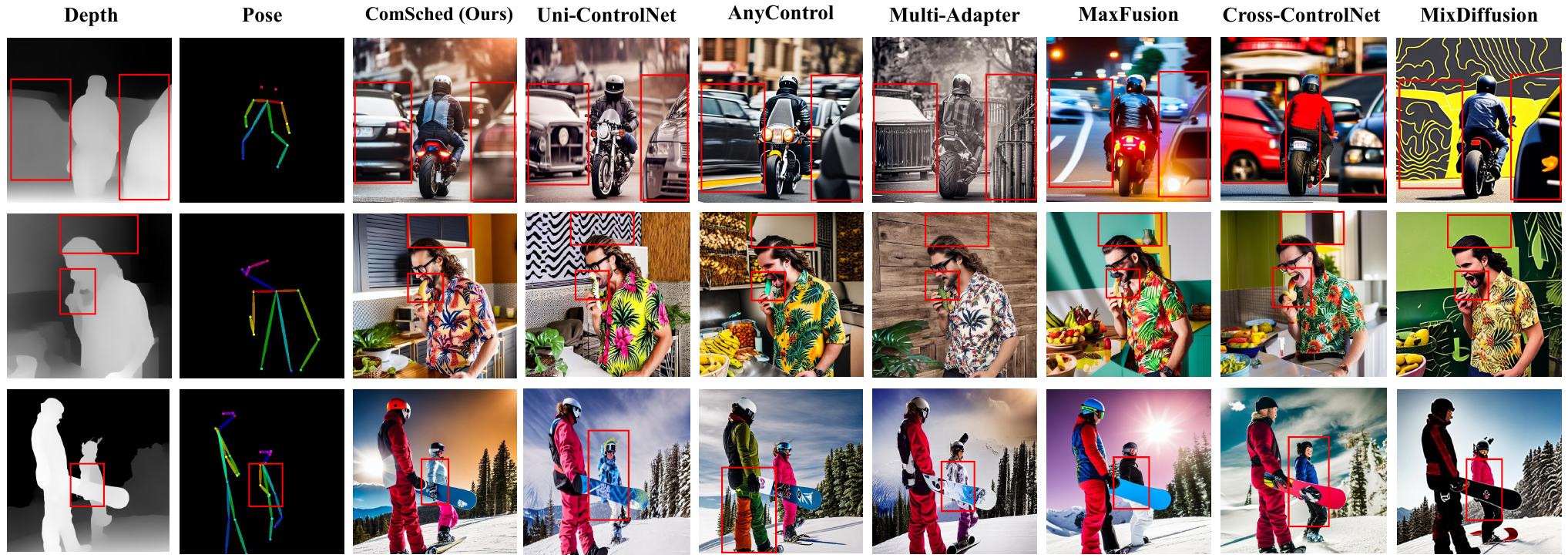}
\caption{Qualitative comparison on Depth$+$Pose. Red boxes highlight representative local differences in structural
coherence and condition adherence. ComSched produces images with more natural structure and better adherence to both conditions. Prompts from top to bottom are: (1) \textit{``A person riding a motorcycle down a street''}; (2) \textit{``A man in a tropical print shirt with glasses and long hair is eating a banana''}; (3) \textit{``A woman with a snowboard with a man standing next to her on a ski slope''}.}
\label{fig:qualitative}
\end{figure*}

\subsection{Experimental Setup}
\label{sec:experimental_setup}

\paragraph{Implementation details.}
We use Stable Diffusion v1.5~\cite{rombach2022high} with condition-specific ControlNet
branches~\cite{zhang2023adding}. Images are generated at $512\!\times\!512$ using 50 DDIM
steps~\cite{song2020denoising} and a classifier-free guidance
scale of $7.5$~\cite{ho2022classifierfree}. Multi-ControlNet uses a constant scale of $0.7$ for every active
branch, while ComSched preserves the same mean scale.
Additional implementation and timing details are provided in
Appendix~\ref{app:implementation}.

\paragraph{Dataset, calibration, and metrics.}
Following AnyControl's COCO-UM protocol~\cite{sun2024anycontrol},
we evaluate on 540 human-centric COCO val2017
images~\cite{lin2014coco} and an expanded 1,964-image
COCO val2017 set for both Depth$+$Pose and Pose$+$Seg
(Appendix~\ref{app:expanded_evaluation}). For each condition-type combination, ComSched estimates one
shared schedule from 50 COCO train2017 calibration images disjoint from the
evaluation sets, with hyperparameters selected
on separate validation splits. Calibration-size sensitivity is evaluated in
Appendix~\ref{app:hyperparameter_sensitivity}.
With COCO captions as prompts, condition adherence is
measured by Depth RMSE, COCO OKS-based Pose AP and
best-matched OKS~\cite{lin2014coco}, mIoU/FWIoU
~\cite{long2015fully}, and Edge F1/SSIM~\cite{wang2004image},
while CLIP~\cite{radford2021clip} and FID
~\cite{heusel2017gans} assess text--image alignment and
distributional quality. Further details are provided in
Appendix~\ref{app:calibration_protocol}.

\subsection{Main Comparison}
\label{sec:main}

\paragraph{Compared methods.}
We compare ComSched with Multi-ControlNet,
Multi-Adapter~\cite{mou2024t2i},
Uni-ControlNet~\cite{zhao2023unicontrolnet}, AnyControl~\cite{sun2024anycontrol},
MaxFusion~\cite{nair2024maxfusion},
MixDiffusion~\cite{wan2026mixdiffusion}, and
Cross-ControlNet~\cite{liu2026crosscontrolnet}.
Cocktail~\cite{hu2023cocktail} with a zero-HED input is
additionally included for Pose$+$Seg. We use official implementations where available and reproduce
MixDiffusion and Cross-ControlNet following their published
formulations. Details are provided in
Appendix~\ref{app:baseline_configurations}.

Table~\ref{tab:main} reports results on two high-conflict pairs and one three-condition setting. Complete metrics and additional qualitative results are
provided in Appendices~\ref{app:full_main_metrics} and
\ref{app:additional_qualitative}.

 \begin{table}[t]
\centering
\small
\setlength{\tabcolsep}{3.5pt}

\begin{tabular}{lccc}
\toprule
Criterion
& W/T/L
& \shortstack{Win\\(\%)}
& \shortstack{Clear-choice\\win (\%)} \\
\midrule
Condition adherence
& 232 / 151 / 97
& 48.3
& 70.5 \\

Structure \& naturalness
& 242 / 137 / 101
& 50.4
& 70.6 \\

Overall preference
& 251 / 129 / 100
& 52.3
& 71.5 \\
\bottomrule
\end{tabular}

\caption{
Blind pairwise user-study results aggregated over
480 comparisons from 24 valid participants.
W/T/L denotes ComSched wins, ties, and baseline wins,
respectively. Clear-choice win excludes ties.
}
\label{tab:user_study}
\end{table}

\paragraph{Two-condition results.}
On Depth$+$Pose, ComSched improves over Multi-ControlNet
by $4.25\%$ in Depth RMSE and $5.00\%$ in Pose AP, while
achieving the best FID. AnyControl obtains
slightly lower Depth RMSE but substantially weaker pose
accuracy, whereas Multi-Adapter, Cross-ControlNet, and MixDiffusion
achieve higher pose accuracy but exhibit weaker depth fidelity
and higher FID than ComSched. On Pose$+$Seg, ComSched achieves the best mIoU and the
second-best FID, and improves Pose AP by $15.23\%$ over
Multi-ControlNet. Cross-ControlNet achieves higher pose accuracy
and the best FID, but substantially lower segmentation fidelity
than ComSched. These
results show that ComSched improves joint condition
adherence without consistently favoring one branch. Per-image comparisons further support
the improvement
(Appendix~\ref{app:joint_success}). Figure~\ref{fig:qualitative} presents representative
Depth$+$Pose comparisons. The same trend persists on the expanded 1,964-image
evaluations, where ComSched improves the primary
structural metrics for both condition pairs, including a
$14.73\%$ Pose AP gain on Pose$+$Seg.
Complete results are reported in
Appendix~\ref{app:expanded_evaluation}.

\paragraph{Three-condition results and four-condition extension.}
On Depth$+$Pose$+$Seg, ComSched achieves the best Depth RMSE,
Pose AP, and FID among the compared methods. Relative to Multi-ControlNet, it improves depth and pose adherence
while maintaining comparable segmentation fidelity, showing that
timestep-dependent scheduling remains effective with three
jointly active branches. Results on the four-condition
Canny$+$Depth$+$Pose$+$Seg setting are provided in
Appendix~\ref{app:four_condition}.

\begin{figure*}[t]
\centering
\includegraphics[width=\textwidth]{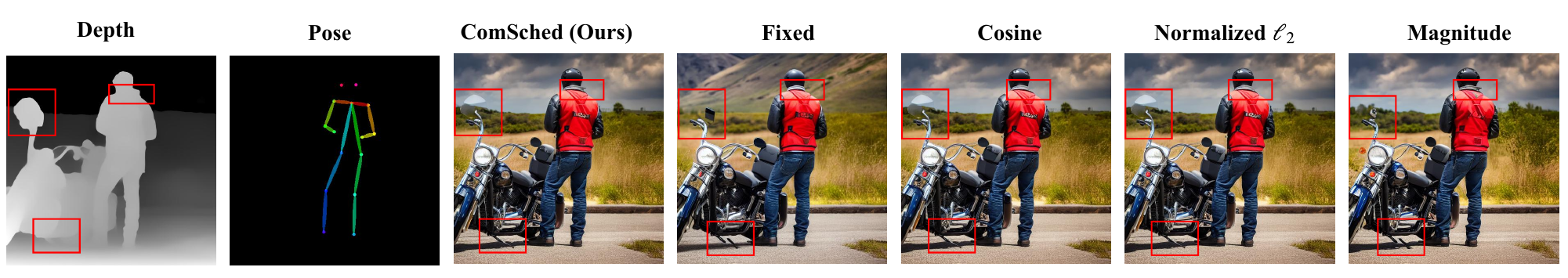}
\caption{
Qualitative ablation of conflict diagnostics on Depth$+$Pose.
All variants use the same prompt, conditions, and random seed.
Red boxes highlight representative local differences.
}
\label{fig:ablation_qualitative}
\end{figure*}

\paragraph{Statistical significance.}
Paired bootstrap analysis confirms that the
structural improvements are not attributable to evaluation-set
sampling variation. On Depth$+$Pose, ComSched reduces Depth RMSE by $1.49$ (95\% CI:
$[0.99,2.05]$); Pose AP and best OKS also improve
significantly. On
Pose$+$Seg, all reported
segmentation and pose metrics improve significantly,
including an absolute Pose AP gain of $0.0197$ (95\% CI:
$[0.0127,0.0267]$). The gains persist on the expanded
1,964-image evaluations. Complete
confidence intervals and evaluation details are provided in
Appendix~\ref{app:bootstrap}.

\paragraph{User study.}
We conduct a blind pairwise study with 24 valid participants,
yielding 480 comparisons across multiple baselines and three condition
settings. ComSched is preferred in $48.3\%$, $50.4\%$, and $52.3\%$
of comparisons for condition adherence, structure and naturalness,
and overall preference, respectively. Excluding ties, its
overall-preference win rate is $71.5\%$. Full results are provided in
Appendix~\ref{app:user_study}.

\subsection{Ablation and Further Analysis}
\label{sec:ablation_analysis}

Unless otherwise stated, ablations are conducted on
Depth$+$Pose with the same mean scale for each branch.

\begin{figure}[t]
\centering
\includegraphics[width=\linewidth]
{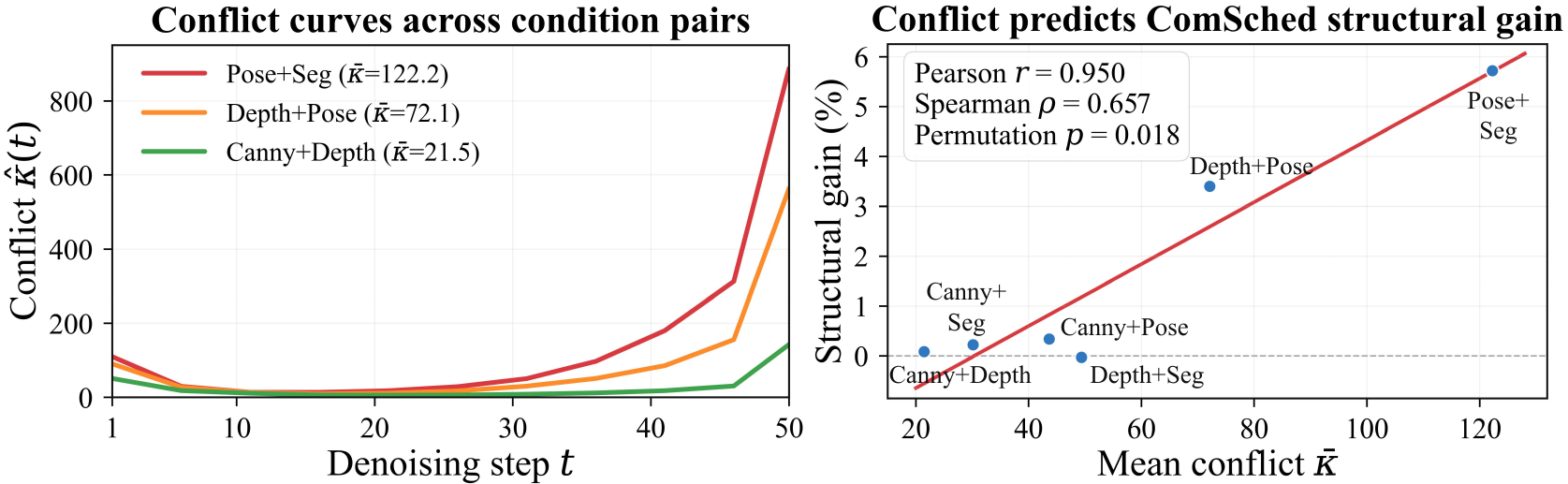}
\caption{
Analysis of the calibrated conflict diagnostic.
(a) Calibration-averaged conflict curves
$\bar{\kappa}(t)$ for three representative condition pairs.
(b) Relationship between mean conflict and the mean signed
structural gain of ComSched over Multi-ControlNet across
all six pairwise combinations. The line denotes a linear fit.
}
\label{fig:analysis}
\end{figure}

\paragraph{Conflict variation across condition pairs.}
We examine whether the diagnostic captures variation across condition pairs and denoising timesteps.
Figure~\ref{fig:analysis}(a) shows that the calibrated conflict
curves vary strongly, motivating timestep-specific rather than fixed branch
scales. Across six condition pairs,
Figure~\ref{fig:analysis}(b) shows a strong association between
mean conflict and mean signed structural gain
(Pearson $r=0.950$, permutation $p=0.018$).
The more moderate Spearman correlation
($\rho=0.657$) indicates that $\bar{\kappa}$ measures scheduling
headroom rather than providing a deterministic ranking.

\paragraph{Scheduling strategy.}
Matched high- versus low-$\kappa$ interventions on 540 paired
images show that suppressing high-$\kappa$ timesteps improves
best OKS on Pose$+$Seg by $0.0197$ and reduces Depth RMSE on Depth$+$Pose
by $1.3638$ (both 95\% CIs exclude zero).
Against validation-tuned $\kappa$-free schedules, ComSched
is statistically comparable to Piecewise on mIoU and
best OKS, and improves best OKS over Start/end by $0.0057$
(95\% CI: $[0.0015,0.0103]$).
Further matched-mean static-scale,
reversed/permuted-profile, and trajectory-shift analyses
are provided in Appendix~\ref{app:scheduling_ablation}.

\paragraph{Conflict diagnostic choice.}
Table~\ref{tab:diagnostic_ablation} compares the proposed
directional conflict proxy with alternative diagnostics.
Cosine and normalized $\ell_2$ obtain slightly lower Depth RMSE,
whereas the proposed proxy achieves the strongest Pose AP,
best OKS, and FID while retaining a substantial depth
improvement. The magnitude-only proxy degrades both structural
conditions, showing that branch magnitude alone is not a
reliable conflict signal.

\begin{table}[t]
\centering
\small
\setlength{\tabcolsep}{3.5pt}
\begin{tabular}{lcccc}
\toprule
Diagnostic & Depth$\downarrow$ & Pose AP$\uparrow$
& best OKS$\uparrow$ & FID$\downarrow$ \\
\midrule
Fixed       & 35.137 & 0.227 & 0.743 & 97.06 \\
Directional FD (Ours) & 33.645 & \textbf{0.238} & \textbf{0.750}
            & \textbf{96.16} \\
Cosine      & 33.413 & 0.235 & 0.747 & 96.56 \\
Normalized $\ell_2$     & \textbf{33.406} & 0.234 & 0.747 & 96.61 \\
Magnitude   & 37.006 & 0.214 & 0.730 & 97.81 \\
\bottomrule
\end{tabular}
\caption{Conflict-diagnostic ablation on Depth$+$Pose.
All scheduled variants use the same optimizer, constraints,
calibration set, and mean-scale budget.}
\label{tab:diagnostic_ablation}
\end{table}

\begin{table}[t]
\centering
\small
\setlength{\tabcolsep}{4pt}
\begin{tabular}{lcccc}
\toprule
Method & Depth$\downarrow$ & Edge F1$\uparrow$
& CLIP$\uparrow$ & FID$\downarrow$ \\
\midrule
Fixed & 35.25 & 0.204 & \textbf{24.79} & 83.96 \\
ComSched (Ours) & \textbf{34.00} & \textbf{0.217}
& 24.64 & \textbf{83.53} \\
\bottomrule
\end{tabular}
\caption{Cross-architecture evaluation on 540 FLUX.1-dev
Depth$+$Canny samples.}
\label{tab:flux}
\end{table}

\paragraph{Cross-architecture applicability.}
We evaluate ComSched on FLUX.1-dev~\cite{flux1dev}
with independent Depth and Canny ControlNet branches. Conflict
profiles and schedules are re-estimated on the FLUX
flow-matching trajectory. Table~\ref{tab:flux} shows that ComSched
significantly improves Depth RMSE and Edge F1, with a slight CLIP
decrease. Because ComSched leaves the text-conditioning pathway and backbone
unchanged, the CLIP change likely arises from image-level
variations induced by temporal reweighting, with text--image alignment largely retained. Complete results
and additional SDXL results are provided in
Appendix~\ref{app:flux_transfer}.

\section{Conclusion}
We present ComSched, a training-free framework for
timestep-dependent coordination of multiple control
branches. It estimates pairwise interactions on a disjoint calibration set and converts them into
mean-scale-preserving schedules, requiring neither retraining
nor additional test-time model evaluations. Experiments demonstrate
improved multi-condition structural fidelity and FID across different condition counts, while results
on Stable Diffusion and FLUX support its cross-backbone applicability.

\section*{Acknowledgments}
This work was supported by the National Natural Science Foundation of China (Grant No. 62602211), the Youth S\&T Talent Support Programme of the Guangdong Provincial Association for Science and Technology (Grant No. SKXRC2026779), and the Guangdong Basic and Applied Basic Research Foundation (Grant No. 2024A1515140109).

\bibliography{aaai2027}

\clearpage
\appendix
\twocolumn[
\begin{center}
{\large\bfseries
When Controls Collide: Conflict-Aware Timestep Scheduling
for Multi-Condition Text-to-Image Generation
\par}
\vspace{0.4em}
{\normalsize Supplementary Material\par}
\end{center}
\vspace{0.8em}
]

\section{Supplementary Theoretical Analysis}
\label{app:theory}

This section provides the derivations underlying
Section~\ref{sec:first_order} and
Section~\ref{sec:second_order}. We first establish
first-order superposition, then derive the leading
second-order composition residual, and finally relate its
localized cross-directional structure to the diagnostic and
scheduling surrogate used by ComSched.

Throughout this section, we assume that
$f_\theta(\cdot,t;p)$ and $g_k(\cdot,t;c_k)$ are continuous
in $t$ and three times continuously differentiable with
respect to the latent state in a neighborhood of the
trajectories considered. We further assume that all branch
schedules are bounded and piecewise continuous on $[0,T]$.
These standard regularity conditions ensure local uniqueness
and smooth dependence of the solution on the auxiliary
parameter $\varepsilon$. We use
$D_x^2f_\theta(x,t;p)[a,b]$ to denote the Hessian of
$f_\theta$ applied as a bilinear form to directions $a$ and
$b$.

\subsection{First-Order Superposition}
\label{app:first_order_derivation}

For an active branch set $\mathcal{A}$, consider the
parameterized controlled dynamics:
\begin{equation}
\begin{aligned}
\dot{x}_t^{(\mathcal{A};\varepsilon)}
={}&
f_\theta
\bigl(x_t^{(\mathcal{A};\varepsilon)},t;p\bigr)
\\
&+
\varepsilon
\sum_{k\in\mathcal{A}}
\alpha_k(t)
g_k
\bigl(x_t^{(\mathcal{A};\varepsilon)},t;c_k\bigr),
\end{aligned}
\label{eq:app_param_dynamics}
\end{equation}
with
$x_0^{(\mathcal{A};\varepsilon)}=x_{\mathrm{init}}$.

At $\varepsilon=0$, all branch terms vanish. The resulting
branch-free trajectory $\bar{x}_t$ is therefore independent
of $\mathcal{A}$ and satisfies
\begin{equation}
\dot{\bar{x}}_t
=
f_\theta(\bar{x}_t,t;p),
\qquad
\bar{x}_0=x_{\mathrm{init}}.
\label{eq:app_base_dynamics}
\end{equation}

Define the first-order response:
\begin{equation}
\eta_t^{(\mathcal{A})}
=
\left.
\partial_\varepsilon
x_t^{(\mathcal{A};\varepsilon)}
\right|_{\varepsilon=0}.
\label{eq:app_eta_def}
\end{equation}
Differentiating
Eq.~\eqref{eq:app_param_dynamics} with respect to
$\varepsilon$ and evaluating at $\varepsilon=0$ gives:
\begin{equation}
\begin{aligned}
\dot{\eta}_t^{(\mathcal{A})}
&=
J_t\eta_t^{(\mathcal{A})}
+
\sum_{k\in\mathcal{A}}
\alpha_k(t)u_{k,t},
\\
\eta_0^{(\mathcal{A})}
&=0,
\end{aligned}
\label{eq:app_first_order_set}
\end{equation}
where
\begin{equation}
J_t
=
D_xf_\theta(\bar{x}_t,t;p),
\qquad
u_{k,t}
=
g_k(\bar{x}_t,t;c_k).
\label{eq:app_first_order_notation}
\end{equation}

The branch Jacobians $D_xg_k$ do not appear in the
first-order variational equation. Their response to a
branch-induced perturbation of the latent state first enters
at second order. This does not imply that $g_k$ is independent
of the latent state, since $u_{k,t}$ is evaluated along the
evolving base trajectory $\bar{x}_t$.

Let $\Phi(t,s)$ denote the state-transition matrix associated
with the linearized backbone dynamics
\begin{equation}
\partial_t\Phi(t,s)
=
J_t\Phi(t,s),
\qquad
\Phi(s,s)=I.
\label{eq:app_phi}
\end{equation}
For a singleton branch $k$, variation of constants yields
\begin{equation}
\eta_t^{(k)}
=
\int_0^t
\Phi(t,s)
\alpha_k(s)u_{k,s}
\,ds.
\label{eq:app_eta_integral}
\end{equation}

Equation~\eqref{eq:app_first_order_set} is linear in both
the state response and its forcing term. Therefore, the sum
of the singleton responses satisfies the same variational
equation and initial condition as
$\eta_t^{(\mathcal{A})}$. By uniqueness,
\begin{equation}
\eta_t^{(\mathcal{A})}
=
\sum_{k\in\mathcal{A}}
\eta_t^{(k)}.
\label{eq:app_eta_superposition}
\end{equation}

Consequently, the controlled trajectory admits the expansion
\begin{equation}
x_t^{(\mathcal{A};\varepsilon)}
=
\bar{x}_t
+
\varepsilon
\sum_{k\in\mathcal{A}}
\eta_t^{(k)}
+
O(\varepsilon^2),
\label{eq:app_first_order_expansion}
\end{equation}
where the remainder is uniform for $t\in[0,T]$ under the
regularity assumptions above. For two branches $i$ and $j$,
the joint trajectory deviation and the sum of the two
single-branch deviations therefore have identical zeroth- and
first-order terms. Their difference begins at
$O(\varepsilon^2)$.

\paragraph{Role of $\varepsilon$.}
The scalar $\varepsilon$ is introduced only to organize the
local perturbation expansion around the branch-free dynamics.
ComSched does not tune or use $\varepsilon$ during calibration
or inference. The practical diagnostic is evaluated at the
fixed-weight reference trajectory described in
Appendix~\ref{app:reference_field_details}, rather than at the
branch-free trajectory used in the theoretical expansion.

\subsection{Second-Order Interaction Decomposition}
\label{app:second_order_derivation}

We next derive the leading term of the composition residual
defined in Eq.~\eqref{eq:composition_error}. Under the
regularity assumptions stated above, the controlled trajectory
admits the expansion:
\begin{equation}
x_t^{(\mathcal{A};\varepsilon)}
=
\bar{x}_t
+
\varepsilon\eta_t^{(\mathcal{A})}
+
\varepsilon^2\xi_t^{(\mathcal{A})}
+
O(\varepsilon^3),
\label{eq:app_second_order_expansion}
\end{equation}
where
\begin{equation}
\xi_t^{(\mathcal{A})}
=
\frac{1}{2}
\left.
\partial_\varepsilon^2
x_t^{(\mathcal{A};\varepsilon)}
\right|_{\varepsilon=0}.
\label{eq:app_xi_def}
\end{equation}
Thus, the conventional factor $1/2$ is absorbed into the
definition of $\xi_t^{(\mathcal{A})}$.

For compactness, define
\begin{equation}
\begin{aligned}
J_t
&=
D_xf_\theta(\bar{x}_t,t;p),
\\
G_{k,t}
&=
D_xg_k(\bar{x}_t,t;c_k),
\\
u_{k,t}
&=
g_k(\bar{x}_t,t;c_k),
\end{aligned}
\label{eq:app_second_order_notation}
\end{equation}
and let
\begin{equation}
H_t[a,b]
=
D_x^2f_\theta(\bar{x}_t,t;p)[a,b]
\label{eq:app_hessian_notation}
\end{equation}
denote the backbone Hessian applied as a bilinear form.

Substituting Eq.~\eqref{eq:app_second_order_expansion} into
Eq.~\eqref{eq:app_param_dynamics} and matching the
$\varepsilon^2$ coefficients gives:
\begin{equation}
\begin{aligned}
\dot{\xi}_t^{(\mathcal{A})}
={}&
J_t\xi_t^{(\mathcal{A})}
+
\frac{1}{2}
H_t
\bigl[
\eta_t^{(\mathcal{A})},
\eta_t^{(\mathcal{A})}
\bigr]
\\
&+
\sum_{k\in\mathcal{A}}
\alpha_k(t)
G_{k,t}
\eta_t^{(\mathcal{A})},
\\
\xi_0^{(\mathcal{A})}
={}&0.
\end{aligned}
\label{eq:app_second_order_xi}
\end{equation}

For two branches $i$ and $j$, define the cross coefficient
\begin{equation}
\xi_{t,\mathrm{cross}}^{(ij)}
=
\xi_t^{(\{i,j\})}
-
\xi_t^{(\{i\})}
-
\xi_t^{(\{j\})}.
\label{eq:app_xi_cross_def}
\end{equation}
Using the first-order identity:
\begin{equation}
\eta_t^{(\{i,j\})}
=
\eta_t^{(i)}
+
\eta_t^{(j)},
\label{eq:app_pair_eta_sum}
\end{equation}
and subtracting the two singleton equations from the joint
equation yields:
\begin{equation}
\begin{aligned}
\dot{\xi}_{t,\mathrm{cross}}^{(ij)}
={}&
J_t\xi_{t,\mathrm{cross}}^{(ij)}
+
H_t
\bigl[
\eta_t^{(i)},
\eta_t^{(j)}
\bigr]
\\
&+
\alpha_i(t)G_{i,t}\eta_t^{(j)}
+
\alpha_j(t)G_{j,t}\eta_t^{(i)},
\\
\xi_{0,\mathrm{cross}}^{(ij)}
={}&0.
\end{aligned}
\label{eq:app_cross_xi_dynamics}
\end{equation}

The second term in
Eq.~\eqref{eq:app_cross_xi_dynamics} arises from the
curvature of the frozen backbone field. The last two terms
are branch-mediated: the latent perturbation induced by one
branch changes the state at which the other branch is
evaluated.

Let $\Phi(t,s)$ be the state-transition matrix defined in
Eq.~\eqref{eq:app_phi}. Variation of constants gives:
\begin{equation}
\begin{aligned}
\xi_{T,\mathrm{cross}}^{(ij)}
=
\int_0^T
\Phi(T,s)
\Bigl(
&
H_s
\bigl[
\eta_s^{(i)},
\eta_s^{(j)}
\bigr]
\\
&+
\alpha_i(s)G_{i,s}\eta_s^{(j)}
\\
&+
\alpha_j(s)G_{j,s}\eta_s^{(i)}
\Bigr)
\,ds.
\end{aligned}
\label{eq:app_cross_xi_integral}
\end{equation}

We therefore decompose the cross coefficient into a
backbone-curvature component
\begin{equation}
\begin{aligned}
\Delta_{T,\mathrm{curv}}^{(ij)}
=
\int_0^T
\Phi(T,s)
H_s
\bigl[
\eta_s^{(i)},
\eta_s^{(j)}
\bigr]
\,ds,
\end{aligned}
\label{eq:app_backbone_curvature}
\end{equation}
and a branch-mediated component
\begin{equation}
\begin{aligned}
\Delta_{T,\mathrm{br}}^{(ij)}
=
\int_0^T
\Phi(T,s)
\Bigl(
&
\alpha_i(s)G_{i,s}\eta_s^{(j)}
\\
&+
\alpha_j(s)G_{j,s}\eta_s^{(i)}
\Bigr)
\,ds.
\end{aligned}
\label{eq:app_branch_component_eta}
\end{equation}

Substituting the first-order response
\begin{equation}
\eta_s^{(k)}
=
\int_0^s
\Phi(s,r)
\alpha_k(r)u_{k,r}
\,dr
\label{eq:app_eta_substitution}
\end{equation}
into Eq.~\eqref{eq:app_branch_component_eta} gives the
nonlocal representation:
\begin{equation}
\Delta_{T,\mathrm{br}}^{(ij)}
=
\int_0^T
\int_0^s
\Phi(T,s)
\mathcal{I}_{ij}(s,r)
\,dr\,ds,
\label{eq:app_second_order_cross}
\end{equation}
where
\begin{equation}
\begin{aligned}
\mathcal{I}_{ij}(s,r)
={}&
\alpha_i(s)\alpha_j(r)
G_{i,s}\Phi(s,r)u_{j,r}
\\
&+
\alpha_j(s)\alpha_i(r)
G_{j,s}\Phi(s,r)u_{i,r}.
\end{aligned}
\label{eq:app_interaction_kernel}
\end{equation}

Equation~\eqref{eq:app_interaction_kernel} makes the temporal
coupling explicit. A perturbation is injected by one branch at
an earlier time $r$, propagated to a later time $s$ through
$\Phi(s,r)$, and then changes the response of the other
branch through its state Jacobian. The interaction is weighted
by the branch scales at both times.

Finally, substituting
Eq.~\eqref{eq:app_second_order_expansion} into the
composition residual gives:
\begin{equation}
\begin{aligned}
\Delta_T^{(ij)}(\varepsilon)
=
\varepsilon^2
\xi_{T,\mathrm{cross}}^{(ij)}
+
O(\varepsilon^3).
\end{aligned}
\label{eq:app_residual_cross_coefficient}
\end{equation}
Combining
Eqs.~\eqref{eq:app_cross_xi_integral}--%
\eqref{eq:app_branch_component_eta} therefore yields:
\begin{equation}
\begin{aligned}
\Delta_T^{(ij)}(\varepsilon)
=
\varepsilon^2
\Bigl(
\Delta_{T,\mathrm{br}}^{(ij)}
+
\Delta_{T,\mathrm{curv}}^{(ij)}
\Bigr)
+
O(\varepsilon^3).
\end{aligned}
\label{eq:app_residual_decomposition}
\end{equation}

This decomposition shows that the branch-mediated
interaction is temporally nonlocal and accompanied by
backbone-curvature effects. We next extract a localized
cross-directional structure from the branch-mediated term to
motivate a practical per-timestep diagnostic.

\subsection{Localized Cross-Directional Structure and
Frozen-Time Lie Bracket}
\label{app:lie}

The branch-mediated coefficient in
Eq.~\eqref{eq:app_second_order_cross} is nonlocal: a
perturbation introduced at an earlier time $r$ is propagated
to a later response time $s$. To obtain a per-timestep
diagnostic, we inspect the localized interaction obtained as
$r$ approaches $s$. Under the regularity assumptions stated
above,
\begin{equation}
\Phi(s,r)\rightarrow I,
\qquad
u_{k,r}\rightarrow u_{k,s}
\quad\text{as}\quad r\rightarrow s.
\label{eq:app_near_diagonal_limit}
\end{equation}
The two corresponding same-time cross-directional responses
are therefore
\begin{equation}
\begin{aligned}
d_{i\leftarrow j,s}
&=
G_{i,s}u_{j,s},
\\
d_{j\leftarrow i,s}
&=
G_{j,s}u_{i,s}.
\end{aligned}
\label{eq:app_directional_sensitivities}
\end{equation}
Here, $d_{i\leftarrow j,s}$ describes how the output of
branch $i$ changes when the latent state is perturbed in the
direction induced by branch $j$, and conversely for
$d_{j\leftarrow i,s}$.

The symmetric and antisymmetric combinations of these
responses are
\begin{align}
B_{ij,s}
&=
d_{i\leftarrow j,s}
+
d_{j\leftarrow i,s},
\label{eq:app_symmetric_coupling}
\\
L_{ij,s}
&=
d_{j\leftarrow i,s}
-
d_{i\leftarrow j,s}.
\label{eq:app_antisymmetric_coupling}
\end{align}
The symmetric term $B_{ij,s}$ measures the total localized
cross-response appearing in the near-diagonal part of the
branch-mediated interaction. The antisymmetric term
$L_{ij,s}$ instead isolates the difference between the two
cross-directions.

To relate this antisymmetric component to the Lie bracket,
freeze the denoising time at $s$ and define
\begin{equation}
g_{k,s}(x)
=
g_k(x,s;c_k).
\label{eq:app_frozen_field}
\end{equation}
For any latent state $x$, the frozen-time Lie bracket is:
\begin{equation}
\begin{aligned}
[g_{i,s},g_{j,s}](x)
={}&
D_xg_{j,s}(x)\,g_{i,s}(x)
\\
&-
D_xg_{i,s}(x)\,g_{j,s}(x).
\end{aligned}
\label{eq:app_lie_bracket}
\end{equation}
Evaluating Eq.~\eqref{eq:app_lie_bracket} at the base state
$\bar{x}_s$ gives:
\begin{equation}
[g_{i,s},g_{j,s}](\bar{x}_s)
=
G_{j,s}u_{i,s}
-
G_{i,s}u_{j,s}
=
L_{ij,s}.
\label{eq:app_local_branch_bracket}
\end{equation}

The bracket has a local order interpretation. Let
$\varphi_{k,s}^{\tau}$ denote the local flow generated by the
frozen-time field $g_{k,s}$:
\begin{equation}
\frac{d}{d\tau}
\varphi_{k,s}^{\tau}(x)
=
g_{k,s}
\bigl(\varphi_{k,s}^{\tau}(x)\bigr),
\qquad
\varphi_{k,s}^{0}(x)=x.
\label{eq:app_local_flow_def}
\end{equation}
For sufficiently small $\tau$,
\begin{equation}
\begin{aligned}
\varphi_{k,s}^{\tau}(x)
={}&
x
+
\tau g_{k,s}(x)
\\
&+
\frac{\tau^2}{2}
D_xg_{k,s}(x)g_{k,s}(x)
+
O(\tau^3).
\end{aligned}
\label{eq:app_single_flow_expansion}
\end{equation}

Define the shared self-response term:
\begin{equation}
\begin{aligned}
R_{ij,s}(x)
=
\frac{1}{2}
\Bigl(
&D_xg_{i,s}(x)g_{i,s}(x)
\\
&+
D_xg_{j,s}(x)g_{j,s}(x)
\Bigr).
\end{aligned}
\label{eq:app_flow_common_term}
\end{equation}
Composing the two local flows in opposite orders gives:
\begin{equation}
\begin{aligned}
\varphi_{j,s}^{\tau}
\circ
\varphi_{i,s}^{\tau}(x)
={}&
x
+
\tau
\bigl(g_{i,s}(x)+g_{j,s}(x)\bigr)
\\
&+
\tau^2
\Bigl(
R_{ij,s}(x)
+
D_xg_{j,s}(x)g_{i,s}(x)
\Bigr)
\\
&+
O(\tau^3),
\end{aligned}
\label{eq:app_flow_ij}
\end{equation}
and
\begin{equation}
\begin{aligned}
\varphi_{i,s}^{\tau}
\circ
\varphi_{j,s}^{\tau}(x)
={}&
x
+
\tau
\bigl(g_{i,s}(x)+g_{j,s}(x)\bigr)
\\
&+
\tau^2
\Bigl(
R_{ij,s}(x)
+
D_xg_{i,s}(x)g_{j,s}(x)
\Bigr)
\\
&+
O(\tau^3).
\end{aligned}
\label{eq:app_flow_ji}
\end{equation}
Subtracting the two expansions yields:
\begin{equation}
\begin{aligned}
\varphi_{j,s}^{\tau}
\circ
\varphi_{i,s}^{\tau}(x)
-
\varphi_{i,s}^{\tau}
\circ
\varphi_{j,s}^{\tau}(x)
={}&
\tau^2
[g_{i,s},g_{j,s}](x)
\\
&+
O(\tau^3).
\end{aligned}
\label{eq:app_flow_commutator}
\end{equation}
Thus, the frozen-time Lie bracket measures the leading local
difference between applying the two branch-induced flows in
opposite orders. A zero bracket indicates local commutativity
of the two frozen-time fields, whereas a nonzero bracket
reveals an order-dependent cross-directional interaction.

\paragraph{Relation to the composition residual.}
The frozen-time bracket is not equal to the full composition
residual. First, the residual in
Eq.~\eqref{eq:app_residual_decomposition} is nonlocal across
denoising time. Second, it contains both branch-mediated and
backbone-curvature components. Third, even within the
localized branch-mediated interaction, local commutativity
eliminates only the antisymmetric component
$L_{ij,s}$, not the symmetric component $B_{ij,s}$.
Accordingly, a vanishing bracket does not imply that the
complete second-order residual vanishes.

We use the antisymmetric structure because it isolates the
directional mismatch between the two branch responses and
provides a principled indicator of local non-commutativity.
The symmetric component is not used in the ComSched
scheduling objective. This choice does not assert
that every nonzero bracket is harmful. Its magnitude
serves as a proxy for the potential of two simultaneously
active branches to interact in an order-sensitive manner.

\paragraph{Connection to the practical estimator.}
ComSched does not explicitly construct the Jacobians in
Eq.~\eqref{eq:app_lie_bracket} or directly evaluate the exact
Lie bracket. Instead, it evaluates unit-scale branch fields at
states from a fixed-weight reference trajectory, normalizes
the perturbation directions, and approximates the two
cross-directional responses using forward finite differences.
Their antisymmetric difference retains the structure of
Eq.~\eqref{eq:app_lie_bracket}.

Because the practical perturbation directions are normalized
and the reference states are generated under fixed-weight
composition rather than along the branch-free trajectory, the
resulting score is an operational Lie-bracket-inspired proxy,
not a direct bracket evaluation. The complete estimator is
specified in
Appendix~\ref{app:finite_difference_details}.

The fields used for this diagnostic correspond to unit-scale
branch activation. Schedule coefficients are not absorbed
into the diagnostic itself; their timestep-dependent
co-activation is introduced separately through the factor
$\alpha_{i,m}\alpha_{j,m}$ in the scheduling objective.

\subsection{From the Diagnostic to the Scheduling Surrogate}
\label{app:schedule_design_identities}

We now connect the localized interaction diagnostic to the
optimization objective used by ComSched. The branch-mediated
kernel in Eq.~\eqref{eq:app_interaction_kernel} contains
products of branch scales evaluated at two times:
$\alpha_i(s)\alpha_j(r)$ and
$\alpha_j(s)\alpha_i(r)$. Under the localized approximation
$r\approx s$, these products reduce to the same-time
co-activation factor
\begin{equation}
\alpha_i(s)\alpha_j(s).
\label{eq:app_local_scale_product}
\end{equation}
This factor measures how strongly branches $i$ and $j$ are
simultaneously active at time $s$.

Let $\kappa_{ij}(s)\geq0$ denote a nonnegative local
interaction score for the pair $(i,j)$. In practice,
$\kappa_{ij}(s)$ is instantiated by the normalized
finite-difference proxy described in
Appendix~\ref{app:finite_difference_details}. Combining this score
with the local scale product motivates the continuous
co-activation surrogate:
\begin{equation}
\mathcal{C}(\alpha)
=
\sum_{\substack{i<j\\i,j\in\mathcal{S}}}
\int_0^T
\alpha_i(s)\alpha_j(s)
\kappa_{ij}(s)
\,ds.
\label{eq:app_bracket_surrogate}
\end{equation}
A large contribution occurs when two branches are strongly
co-activated at a time with a large interaction score.
Reducing either scale at that time decreases the surrogate
cost. Equation~\eqref{eq:app_bracket_surrogate} is a
scheduling surrogate motivated by the localized
cross-directional interaction; it is neither an equality nor
an upper bound for the complete composition residual in
Eq.~\eqref{eq:app_residual_decomposition}.

For the practical $M$-step denoising process, let
$\bar{\kappa}_{ij,m}$ be the calibration-averaged interaction
score at step $t_m$. Treating each denoising update as one
discrete scheduling location gives:
\begin{equation}
\mathcal{C}_{\mathrm{disc}}(\alpha)
=
\sum_{m=1}^{M}
\sum_{\substack{i<j\\i,j\in\mathcal{S}}}
\alpha_{i,m}\alpha_{j,m}
\bar{\kappa}_{ij,m}.
\label{eq:app_discrete_surrogate}
\end{equation}
This is the interaction term in
Eq.~\eqref{eq:schedule_objective}. The diagnostic is
estimated using unit-scale branch fields, while the
timestep-dependent branch strengths enter separately through
$\alpha_{i,m}\alpha_{j,m}$.

Interaction reduction alone could produce rapidly varying
or highly concentrated schedules. We therefore add the
discrete smoothness penalty:
\begin{equation}
\mathcal{R}(\alpha)
=
\sum_{k\in\mathcal{S}}
\sum_{m=2}^{M}
\bigl(
\alpha_{k,m}-\alpha_{k,m-1}
\bigr)^2.
\label{eq:app_smoothness_penalty}
\end{equation}
The resulting objective is:
\begin{equation}
\mathcal{J}(\alpha)
=
\mathcal{C}_{\mathrm{disc}}(\alpha)
+
\gamma\mathcal{R}(\alpha),
\qquad
\gamma\geq0.
\label{eq:app_complete_surrogate}
\end{equation}

For each branch $k$, ComSched imposes the discrete budget
constraint:
\begin{equation}
\frac{1}{M}
\sum_{m=1}^{M}
\alpha_{k,m}
=
\bar{\lambda}_k,
\label{eq:app_mean_scale_budget}
\end{equation}
or equivalently
\begin{equation}
\sum_{m=1}^{M}
\alpha_{k,m}
=
M\bar{\lambda}_k.
\label{eq:app_total_scale_budget}
\end{equation}
Thus, the scheduled branch has the same raw mean scale as
the corresponding fixed-weight baseline. The constraint
prevents gains from being attributed simply to increasing or
decreasing the average conditioning scale. It does not imply
that the schedule preserves the branch-output norm, its
terminal influence, or its complete first-order trajectory
response.

The box constraints
\begin{equation}
\alpha_{\min}
\leq
\alpha_{k,m}
\leq
\alpha_k^{\max}
\label{eq:app_box_constraints}
\end{equation}
limit the amount of temporal redistribution. The lower bound
prevents complete branch deactivation, whereas the upper
bound prevents excessive amplification. Combining
Eqs.~\eqref{eq:app_discrete_surrogate},
\eqref{eq:app_smoothness_penalty},
\eqref{eq:app_total_scale_budget}, and
\eqref{eq:app_box_constraints} gives exactly the constrained
optimization problem in
Eq.~\eqref{eq:schedule_objective}.

\paragraph{Uniform-interaction control.}
The Uniform-$\kappa$ ablation is conducted for the
two-branch Depth$+$Pose setting using the block-coordinate
solver described in
Appendix~\ref{app:optimization_details}. Suppose that:
\begin{equation}
\bar{\kappa}_{ij,m}
=
\kappa_0
\qquad
\text{for all }m,
\label{eq:app_uniform_kappa}
\end{equation}
and that the other branch is fixed at its constant baseline,
for example
$\alpha_{j,m}=\bar{\lambda}_j$. The interaction term in the
update for branch $i$ becomes:
\begin{equation}
\kappa_0\bar{\lambda}_j
\sum_{m=1}^{M}\alpha_{i,m}
=
\kappa_0\bar{\lambda}_j
M\bar{\lambda}_i,
\label{eq:app_uniform_block_cost}
\end{equation}
which is constant under the mean-scale constraint.
Because the experiment uses $\gamma>0$, the block update is
determined by the smoothness penalty, whose minimum under
the mean-scale constraint is attained by
\begin{equation}
\alpha_{i,m}
=
\bar{\lambda}_i
\qquad
\text{for all }m.
\label{eq:app_uniform_constant_solution}
\end{equation}
Starting from the fixed schedule, each block therefore
remains constant, and the Uniform-$\kappa$ solver returns the
Fixed schedule. This explains the behavior observed in the
scheduling ablation. The statement applies to this
two-branch block-coordinate configuration and initialization;
it does not assert that the constant schedule is the unique
global optimum of every multi-branch bilinear formulation.

\section{Additional Method and Implementation Details}
\label{app:method_details}

\subsection{Calibration Set and Reference Trajectory}
\label{app:reference_field_details}

For each condition-type set $\mathcal{S}$, ComSched
constructs one reusable schedule from a calibration set
$\mathcal{D}_{\mathrm{cal}}^{\mathcal{S}}$. We use 50
human-centric images from COCO train2017. The calibration
image IDs are disjoint from all COCO val2017 evaluation sets,
including the 540-image main evaluation and the expanded
1,964-image evaluations.

The same underlying calibration image IDs are reused across
condition-type sets. For each set $\mathcal{S}$, we extract
only the required condition maps and independently estimate
its interaction profiles and schedule. For example,
Depth$+$Pose uses the corresponding depth and pose
conditions, whereas Depth$+$Pose$+$Seg additionally uses
the segmentation condition. A schedule estimated for one
condition-type set is not transferred to a different set.

For each calibration example $n$, we generate a reference
trajectory using the frozen multi-branch pipeline with the
constant baseline scales
$\{\bar{\lambda}_k\}_{k\in\mathcal{S}}$. In the SD v1.5
experiments, $\bar{\lambda}_k=0.7$ for every active branch.
The prompt, condition maps, random seed, sampler, and all
model parameters remain fixed while collecting the
trajectory.

Let
\begin{equation}
\left\{
x_{\mathrm{ref},t_m}^{(n)}
\right\}_{m=1}^{M}
\label{eq:app_reference_trajectory}
\end{equation}
denote the resulting reference states. Here,
$x_{\mathrm{ref},t_m}^{(n)}$ is the raw latent state at the
beginning of denoising step $t_m$, before applying the
scheduler-specific model-input scaling. We save this
pre-scaling latent rather than the scaled denoiser input.

When evaluating a branch field or a finite-difference
perturbation at a saved state, we reapply the same scheduler
input transformation used by the original sampling pipeline.
Denoting this transformation at timestep $t_m$ by
$\operatorname{ScaleInput}_{t_m}$, the corresponding model
input is:
\begin{equation}
\widetilde{x}_{\mathrm{ref},t_m}^{(n)}
=
\operatorname{ScaleInput}_{t_m}
\left(
x_{\mathrm{ref},t_m}^{(n)}
\right).
\label{eq:app_scheduler_scaled_reference}
\end{equation}
For a perturbed raw latent $x+\Delta x$, the transformation
is likewise applied after perturbation:
\begin{equation}
\widetilde{x+\Delta x}
=
\operatorname{ScaleInput}_{t_m}
\left(
x+\Delta x
\right).
\label{eq:app_scheduler_scaled_perturbation}
\end{equation}
This ensures that every probing evaluation follows the same
scheduler convention as standard denoising.

The reference trajectory used in calibration should be
distinguished from the branch-free trajectory $\bar{x}_t$
introduced in Appendix~\ref{app:theory}. The branch-free
trajectory is an analytical expansion point used to expose
the leading interaction structure. In contrast,
$x_{\mathrm{ref},t_m}^{(n)}$ is an operational reference
state generated under fixed-weight multi-branch composition.
The practical finite-difference diagnostic is evaluated at
these fixed-weight reference states.

The calibration set is used only to generate reference
trajectories, estimate pairwise interaction profiles, and
construct schedule tables. Evaluation images and their
condition-fidelity, CLIP, and FID results are not accessed
during calibration. Hyperparameters are selected on separate
validation splits and frozen before evaluation. Once
constructed, each schedule is reused for every test image
with the same condition-type set.

\subsection{Effective Branch Fields and
Finite-Difference Estimation}
\label{app:finite_difference_details}

For each calibration example $n$ and saved reference state
$x_{\mathrm{ref},t_m}^{(n)}$, ComSched evaluates the
effective field of each branch in isolation. All model
parameters are frozen, and the prompt, negative prompt,
condition maps, timestep, classifier-free guidance scale,
and scheduler configuration are kept fixed across the
evaluations described below.

Let
\begin{equation}
\mathcal{E}_{k,m}^{(n)}(x)
=
\epsilon_\theta^{\mathrm{CFG}}
\Bigl(
\operatorname{ScaleInput}_{t_m}(x),
t_m,p^{(n)};
\mathrm{CN}_k(c_k^{(n)})
\Bigr)
\label{eq:app_controlled_cfg_prediction}
\end{equation}
denote the CFG-guided noise prediction obtained when only
branch $k$ is enabled at unit control scale and all other
control branches are disabled. Similarly, let
\begin{equation}
\mathcal{E}_{0,m}^{(n)}(x)
=
\epsilon_\theta^{\mathrm{CFG}}
\Bigl(
\operatorname{ScaleInput}_{t_m}(x),
t_m,p^{(n)};
\varnothing
\Bigr)
\label{eq:app_uncontrolled_cfg_prediction}
\end{equation}
denote the corresponding prediction with all control
branches disabled. The unit-scale effective branch field is
then
\begin{equation}
g_{k,m}^{(n)}(x)
=
\mathcal{E}_{k,m}^{(n)}(x)
-
\mathcal{E}_{0,m}^{(n)}(x).
\label{eq:app_effective_branch_field}
\end{equation}
This subtraction removes the shared backbone and text-guided
component and retains the change in the CFG prediction
induced by branch $k$.

At the saved reference latent, define
\begin{equation}
x_m^{(n)}
=
x_{\mathrm{ref},t_m}^{(n)},
\qquad
v_{k,m}^{(n)}
=
g_{k,m}^{(n)}(x_m^{(n)}).
\label{eq:app_reference_branch_vector}
\end{equation}
The vectors $v_{k,m}^{(n)}$ are evaluated using unit branch
scales regardless of the baseline scales used to generate the
reference trajectory.

To make perturbation magnitudes comparable across branches
and timesteps, we normalize each branch direction and rescale
it to the norm of the current latent:
\begin{equation}
\widetilde{v}_{k,m}^{(n)}
=
\frac{
v_{k,m}^{(n)}
}{
\left\|v_{k,m}^{(n)}\right\|_2
}
\left\|x_m^{(n)}\right\|_2.
\label{eq:app_normalized_direction}
\end{equation}
In implementation, the denominator is protected against a
zero norm using the same numerical-stability convention as
the field evaluation.

For a branch pair $i<j$, the response of branch $j$ to a
small displacement along the normalized direction of branch
$i$ is estimated by a forward finite difference:
\begin{equation}
\begin{aligned}
d_{j\leftarrow i,m}^{(n)}
=
\frac{1}{h_{\mathrm{fd}}}
\Bigl[
&
g_{j,m}^{(n)}
\bigl(
x_m^{(n)}
+
h_{\mathrm{fd}}
\widetilde{v}_{i,m}^{(n)}
\bigr)
\\
&-
g_{j,m}^{(n)}
\bigl(
x_m^{(n)}
\bigr)
\Bigr].
\end{aligned}
\label{eq:app_forward_fd_ji}
\end{equation}
The reverse cross-directional response is
\begin{equation}
\begin{aligned}
d_{i\leftarrow j,m}^{(n)}
=
\frac{1}{h_{\mathrm{fd}}}
\Bigl[
&
g_{i,m}^{(n)}
\bigl(
x_m^{(n)}
+
h_{\mathrm{fd}}
\widetilde{v}_{j,m}^{(n)}
\bigr)
\\
&-
g_{i,m}^{(n)}
\bigl(
x_m^{(n)}
\bigr)
\Bigr].
\end{aligned}
\label{eq:app_forward_fd_ij}
\end{equation}
For every perturbed raw latent, scheduler input scaling is
reapplied after adding the perturbation, as specified in
Eq.~\eqref{eq:app_scheduler_scaled_perturbation}. We use
\begin{equation}
h_{\mathrm{fd}}=10^{-4}
\label{eq:app_fd_step}
\end{equation}
throughout the SD v1.5 experiments.

The per-example pairwise interaction score is
\begin{equation}
\widehat{\kappa}_{ij,m}^{(n)}
=
\frac{
\left\|
d_{j\leftarrow i,m}^{(n)}
-
d_{i\leftarrow j,m}^{(n)}
\right\|_2
}{
\left\|v_{i,m}^{(n)}\right\|_2
\left\|v_{j,m}^{(n)}\right\|_2
+
\delta
},
\label{eq:app_kappa_fd}
\end{equation}
where
\begin{equation}
\delta=10^{-8}
\label{eq:app_kappa_stability}
\end{equation}
is used only to stabilize the denominator. The
finite-difference step $h_{\mathrm{fd}}$ and the denominator
constant $\delta$ serve different purposes and are not
interchangeable hyperparameters.

The numerator of
Eq.~\eqref{eq:app_kappa_fd} retains the antisymmetric
cross-directional structure motivated by the frozen-time Lie
bracket. However, it is not an exact Lie-bracket evaluation:
the perturbation directions are normalized, the derivative
actions are approximated by forward finite differences, and
the fields are evaluated at fixed-weight reference states
rather than at the branch-free theoretical trajectory.

No automatic-differentiation graph, Jacobian matrix, or exact
Jacobian--vector product is constructed. All additional field
evaluations are performed only during offline calibration.
Test-time inference uses only the resulting schedule table and
does not evaluate
Eq.~\eqref{eq:app_kappa_fd}.

\subsection{Sparse Sampling and Interaction-Profile
Construction}
\label{app:profile_construction}

Evaluating the finite-difference diagnostic at every
denoising step would substantially increase the one-time
calibration cost. We therefore estimate each per-example
interaction sequence at a sparse set of timesteps and
interpolate it over the full sampling trajectory.

For the $M=50$ DDIM steps used in the SD v1.5 experiments,
the probed timestep indices are
\begin{equation}
\mathcal{M}_{\mathrm{probe}}
=
\{1,6,11,\ldots,46,50\}.
\label{eq:app_probe_timesteps}
\end{equation}
These correspond to the zero-indexed implementation indices
$\{0,5,10,\ldots,45,49\}$. Including the final step ensures
that the interpolation covers the complete denoising
trajectory.

For each calibration example $n$ and branch pair $i<j$, we
first evaluate
$\widehat{\kappa}_{ij,m}^{(n)}$ only for
$m\in\mathcal{M}_{\mathrm{probe}}$ using
Eq.~\eqref{eq:app_kappa_fd}. We then linearly interpolate
this sparse per-example sequence to all
$m=1,\ldots,M$. Let
$\kappa_{ij,m}^{(n),\mathrm{full}}$ denote the resulting
length-$M$ sequence.

The interpolation is performed independently for every
calibration example before aggregation. The final interaction
profile is
\begin{equation}
\bar{\kappa}_{ij,m}
=
\frac{1}{N_{\mathrm{cal}}}
\sum_{n=1}^{N_{\mathrm{cal}}}
\kappa_{ij,m}^{(n),\mathrm{full}}.
\label{eq:app_profile_average}
\end{equation}
The implementation therefore follows sparse estimation,
per-example interpolation, and cross-example averaging, in
that order. It does not first average the sparse values across
examples and then interpolate the averaged sequence.

For a condition-type set with $K$ active branches, this
procedure produces one profile
$\{\bar{\kappa}_{ij,m}\}_{m=1}^{M}$ for every pair
$i<j$, resulting in $\binom{K}{2}$ profiles. These
calibration-averaged profiles are then passed to the schedule
optimization described below.

\subsection{Schedule Optimization and Solver Configurations}
\label{app:optimization_details}

All branch schedules are initialized from the constant
fixed-weight baseline:
\begin{equation}
\alpha_{k,m}^{(0)}
=
\bar{\lambda}_k,
\qquad
k\in\mathcal{S},
\quad
m=1,\ldots,M.
\label{eq:app_schedule_initialization}
\end{equation}
Because the selected bounds satisfy
$\alpha_{\min}\leq\bar{\lambda}_k\leq
\alpha_k^{\max}$, this initialization is feasible under both
the box constraints and the mean-scale budget.

\paragraph{Depth$+$Pose block-coordinate solver.}
For the Depth$+$Pose setting, we optimize complete branch
schedules using block-coordinate updates. Let
\begin{equation}
\boldsymbol{\alpha}_k
=
(\alpha_{k,1},\ldots,\alpha_{k,M})
\label{eq:app_branch_schedule_vector}
\end{equation}
denote the schedule of branch $k$. We use the convention
$\bar{\kappa}_{kj,m}=\bar{\kappa}_{jk,m}$ and define
\begin{equation}
q_{k,m}
=
\sum_{j\in\mathcal{S}\setminus\{k\}}
\alpha_{j,m}\bar{\kappa}_{kj,m}.
\label{eq:app_block_linear_coeff}
\end{equation}
When all other branch schedules are fixed, the update for
branch $k$ becomes
\begin{equation}
\begin{aligned}
\min_{\boldsymbol{\alpha}_k}\quad
&
\sum_{m=1}^{M}
q_{k,m}\alpha_{k,m}
+
\gamma
\sum_{m=2}^{M}
(\alpha_{k,m}-\alpha_{k,m-1})^2
\\
\text{s.t.}\quad
&
\sum_{m=1}^{M}
\alpha_{k,m}
=
M\bar{\lambda}_k,
\\
&
\alpha_{\min}
\leq
\alpha_{k,m}
\leq
\alpha_k^{\max},
\quad
m=1,\ldots,M.
\end{aligned}
\label{eq:app_block_qp}
\end{equation}
For a fixed set of other schedules, this block objective is
a convex quadratic function with one linear equality
constraint and box constraints. We solve each block using
SLSQP and alternate between the two complete branch
schedules.

Each block subproblem is solved using SLSQP with at most
500 iterations and an objective-function tolerance of
$10^{-12}$. We perform at most eight block-coordinate
sweeps and terminate early when the absolute change in the
full objective between consecutive sweeps is below
$10^{-8}$.

\paragraph{Joint solver for the remaining settings.}
Pose$+$Seg and the settings with three or more active
branches use the generic joint optimizer. All branch
schedules are flattened into a single optimization vector and
optimized simultaneously using SLSQP. The objective is the
complete pairwise interaction term plus the temporal
smoothness penalty in
Eq.~\eqref{eq:schedule_objective}, with one mean-budget
equality constraint per branch and the same timestepwise box
constraints.

Unlike an individual block subproblem, the joint objective
contains bilinear terms between simultaneously optimized
branch schedules and is therefore not globally convex. We
solve it as a constrained nonlinear program using SLSQP,
with at most 200 iterations and an objective-function
tolerance of $10^{-5}$. The frozen solver, bounds, and smoothness
settings are summarized in Table~\ref{tab:app_schedule_settings}.

\subsection{Complete ComSched Algorithm}
\label{app:comsched_algorithm}

Algorithm~\ref{alg:comsched} summarizes the complete offline
calibration and test-time application procedure.

\begin{algorithm}[t]
\small
\caption{ComSched}
\label{alg:comsched}
\begin{algorithmic}[1]

\REQUIRE Frozen backbone and branches
$\{\mathrm{CN}_k\}_{k\in\mathcal{S}}$
\REQUIRE Calibration set
$\mathcal{D}_{\mathrm{cal}}^{\mathcal{S}}$,
baseline scales $\{\bar{\lambda}_k\}$,
and timesteps $\{t_m\}_{m=1}^{M}$
\ENSURE Schedule table
$\mathbf{A}^{\mathcal{S}}
=\{\alpha_{k,m}\}$

\STATE \textbf{Offline calibration}

\FOR{$n=1$ \TO $N_{\mathrm{cal}}$}

\STATE Run fixed-weight multi-branch denoising using
$\alpha_{k,m}=\bar{\lambda}_k$.

\STATE Save the raw pre-scheduler-scale reference states
$\{x_{\mathrm{ref},t_m}^{(n)}\}_{m=1}^{M}$.

\FOR{$m\in\mathcal{M}_{\mathrm{probe}}$}

\FOR{$k\in\mathcal{S}$}

\STATE Evaluate the unit-scale field
$v_{k,m}^{(n)}
=g_{k,m}^{(n)}(x_{\mathrm{ref},t_m}^{(n)})$.

\STATE Construct the normalized direction
$\widetilde{v}_{k,m}^{(n)}$ using
Eq.~\eqref{eq:app_normalized_direction}.

\ENDFOR

\FOR{all pairs $i<j$, $i,j\in\mathcal{S}$}

\STATE Compute both forward finite-difference responses.

\STATE Compute
$\widehat{\kappa}_{ij,m}^{(n)}$
using Eq.~\eqref{eq:app_kappa_fd}.

\ENDFOR

\ENDFOR

\FOR{all pairs $i<j$, $i,j\in\mathcal{S}$}

\STATE Linearly interpolate the sparse per-example sequence
to all $M$ steps.

\ENDFOR

\ENDFOR

\STATE Average the interpolated sequences over calibration
examples to obtain $\bar{\kappa}_{ij,m}$.

\STATE Solve Eq.~\eqref{eq:schedule_objective} using the
solver configuration in
Appendix~\ref{app:optimization_details}.

\STATE Store the resulting schedule table
$\mathbf{A}^{\mathcal{S}}$.

\STATE \textbf{Test-time inference}

\STATE Sample
$x_{\mathrm{init}}\sim\mathcal{N}(0,I)$.

\FOR{$m=1$ \TO $M$}

\STATE Retrieve the scale vector
$[\alpha_{k,m}]_{k\in\mathcal{S}}$
from $\mathbf{A}^{\mathcal{S}}$.

\STATE Perform one standard multi-branch denoising step
using the retrieved scales.

\ENDFOR

\STATE \textbf{return} the generated image

\end{algorithmic}
\end{algorithm}

\begin{table}[t]
\centering
\small
\setlength{\tabcolsep}{3pt}
\begin{tabular}{@{}p{0.33\columnwidth}
                p{0.31\columnwidth}cc@{}}
\toprule
Condition-type set
& Solver
& Bounds
& $\gamma$
\\
\midrule
Depth$+$Pose
& \shortstack[l]{Block-coordinate\\SLSQP}
& $[0.3,0.8]$
& 8
\\
Pose$+$Seg
& \shortstack[l]{Joint\\SLSQP}
& $[0.3,0.8]$
& 8
\\
Depth$+$Pose$+$Seg
& \shortstack[l]{Joint\\SLSQP}
& $[0.5,0.8]$
& 32
\\
\shortstack[l]{Canny$+$\\Depth$+$\\Pose$+$Seg}
& \shortstack[l]{Joint\\SLSQP}
& $[0.5,0.8]$
& 16
\\
\bottomrule
\end{tabular}
\caption{
Frozen schedule-optimization settings used in the main
SD v1.5 experiments and multi-condition extensions.
Every active branch has baseline and scheduled mean scale
$0.7$. Hyperparameters are selected on separate validation
splits and frozen before evaluation.
}
\label{tab:app_schedule_settings}
\end{table}

\subsection{Test-Time Application and Computational Cost}
\label{app:implementation}
\label{app:timing_details}

\paragraph{SD v1.5 generation settings.}
We use \url{runwayml/stable-diffusion-v1-5} with the
released depth, OpenPose, segmentation, and Canny
ControlNet checkpoints from \url{lllyasviel}.
Unless otherwise specified, all SD v1.5 experiments generate
$512\times512$ images using 50 DDIM steps,
classifier-free guidance scale $7.5$, and generation seed
$12345$. Fixed Multi-ControlNet assigns scale $0.7$ to
every active branch at every timestep. ComSched uses the
same checkpoints, sampler, guidance configuration, prompts,
condition maps, and random seeds, while replacing only the
constant branch scales with the precomputed schedule.

\paragraph{Schedule application.}
For a condition-type set with $K$ branches, the stored
schedule has shape $K\times M$. At denoising step $t_m$,
ComSched reads
\begin{equation}
\boldsymbol{\alpha}_m
=
[\alpha_{k,m}]_{k\in\mathcal{S}}
\label{eq:app_inference_scale_vector}
\end{equation}
and passes these values directly as the conditioning scales
of the corresponding ControlNet branches. The resulting
multi-scale ControlNet residuals are multiplied by their
timestep-specific scales, summed at corresponding U-Net
levels, and injected into the frozen denoising backbone.

No additional normalization or rescaling is applied to the
SD v1.5 schedule during inference. All other denoising
operations remain identical to fixed Multi-ControlNet.
Consequently, test-time generation requires only a
per-timestep table lookup and introduces no additional
ControlNet or U-Net evaluations.

\paragraph{Runtime.}
Conflict estimation and schedule optimization are performed
once offline for each condition-type set. On 50 calibration
images, conflict estimation requires 511.60 seconds and
schedule optimization requires 4.73 seconds, yielding a
total offline cost of 516.33 seconds, or approximately
8.61 minutes.

Runtime is measured on a single NVIDIA RTX A6000 excluding model loading.
Multi-ControlNet and ComSched require
$3.981\pm0.220$ and $3.961\pm0.127$ seconds per image,
respectively. The difference is within normal run-to-run
variation, consistent with the fact that ComSched changes
only the timestep-dependent scale lookup and performs the
same network evaluations as the fixed-weight baseline.

\section{Additional Experimental Details and Results}
\label{app:additional_experiments}

\subsection{Compared-Method Configurations}
\label{app:baseline_configurations}

We use official implementations and released checkpoints
where available. All methods within each condition setting
use the same evaluation image IDs, prompts, and saved
condition maps whenever supported by their input interfaces.
No compared method is retrained or tuned on the calibration
or evaluation images.

\paragraph{Fixed and official baselines.}
Multi-ControlNet uses the same SD v1.5 backbone and
condition-specific ControlNet checkpoints as ComSched, with
a constant scale of $0.7$ for every active branch throughout
all 50 denoising steps. Multi-Adapter uses the official
T2I-Adapter implementation and released condition-specific
adapters with its standard multi-condition inference
procedure. Uni-ControlNet, AnyControl, and MaxFusion use
their official released checkpoints and native inference
configurations.

\paragraph{Reproduced baselines.}
MixDiffusion and Cross-ControlNet are reproduced following
their published formulations using released pretrained
components. MixDiffusion uses the standard SD v1.5
T2I-Adapter checkpoints for depth and pose.
Cross-ControlNet uses fixed branch scales $[1,2]$ for
Depth$+$Pose and $[2,1]$ for Pose$+$Seg. These settings
are fixed before the full evaluation and are not tuned on
the evaluation images.

\paragraph{Cocktail.}
For Pose$+$Seg, we use Cocktail's official
HED$+$Seg$+$Pose checkpoint. Because it does not provide
a native Pose$+$Seg checkpoint, the HED input is replaced
by an all-zero image while the pose and segmentation inputs
remain active. We denote this configuration as
Cocktail (zero-HED).

\begin{figure}[t]
\centering
\includegraphics[width=\columnwidth]
{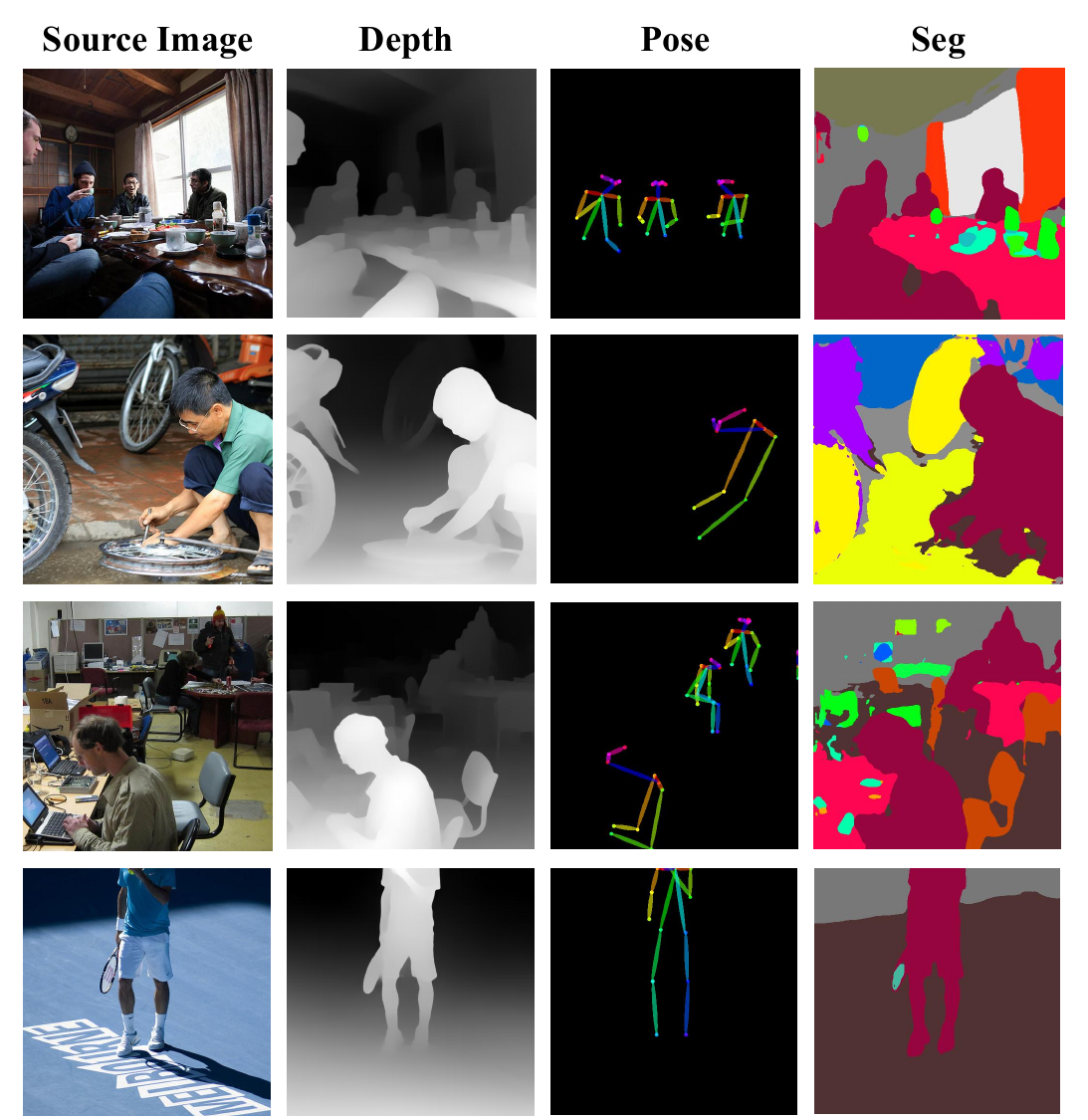}
\caption{
Representative condition extraction results. From each
source image, we extract depth, body pose, and semantic
segmentation conditions using the preprocessing pipeline
employed throughout the experiments.
}
\label{fig:condition_extraction}
\end{figure}

\begin{table*}[t]
\centering
\small
\setlength{\tabcolsep}{4.5pt}
\begin{tabular}{@{}lccc|ccc@{}}
\toprule
Variant
& $\gamma$
& Bounds
& $N_{\mathrm{cal}}$
& \shortstack{Depth gain\\(\%) $\uparrow$}
& \shortstack{Pose AP gain\\(\%) $\uparrow$}
& \shortstack{Best OKS gain\\(\%) $\uparrow$}
\\
\midrule
Default
& 8 & $[0.3,0.8]$ & 50
& 5.66 & $-3.49$ & 0.51
\\
\midrule
$\gamma=3$
& 3 & $[0.3,0.8]$ & 50
& 5.94 & $-6.11$ & 0.69
\\
$\gamma=5$
& 5 & $[0.3,0.8]$ & 50
& 6.40 & $-3.77$ & 0.29
\\
$\gamma=12$
& 12 & $[0.3,0.8]$ & 50
& 5.81 & $-5.26$ & 0.70
\\
\midrule
Bounds $[0.5,0.9]$
& 8 & $[0.5,0.9]$ & 50
& 5.50 & $-5.30$ & 0.00
\\
Bounds $[0.6,0.8]$
& 8 & $[0.6,0.8]$ & 50
& 2.64 & $-4.06$ & 0.84
\\
Bounds $[0.55,0.85]$
& 8 & $[0.55,0.85]$ & 50
& 3.64 & 2.41 & 1.62
\\
\midrule
$N_{\mathrm{cal}}=10$
& 8 & $[0.3,0.8]$ & 10
& 5.62 & $-2.27$ & 0.76
\\
$N_{\mathrm{cal}}=25$
& 8 & $[0.3,0.8]$ & 25
& 5.66 & $-4.35$ & 0.75
\\
\bottomrule
\end{tabular}
\caption{
Sensitivity to the temporal smoothness weight, schedule
bounds, and calibration-set size on Depth$+$Pose.
Values are relative changes over Multi-ControlNet; positive
values indicate improvement. All scheduled variants preserve
the same mean branch scales.
}
\label{tab:hyperparameter_sensitivity}
\end{table*}

\begin{table*}[t]
\centering
\small
\setlength{\tabcolsep}{5pt}
\begin{tabular}{@{}llccccc@{}}
\toprule
Setting
& Method
& Depth$\downarrow$
& mIoU$\uparrow$
& Pose AP$\uparrow$
& CLIP$\uparrow$
& FID$\downarrow$
\\
\midrule
Depth$+$Pose
& Multi-ControlNet
& 33.4824 & -- & 0.1701 & \textbf{25.2481} & 42.2964
\\
& ComSched
& \textbf{32.3450} & -- & \textbf{0.1735}
& 25.1725 & \textbf{41.6818}
\\
\midrule
Pose$+$Seg
& Multi-ControlNet
& -- & 0.1805 & 0.0986
& \textbf{25.2566} & 46.5861
\\
& ComSched
& -- & \textbf{0.1882} & \textbf{0.1132}
& 25.2256 & \textbf{46.2244}
\\
\bottomrule
\end{tabular}
\caption{
Expanded 1,964-image evaluation.
ComSched improves the primary condition-fidelity metrics and
FID for both condition pairs, while CLIP changes only
slightly.
}
\label{tab:expanded_evaluation}
\end{table*}

\subsection{Evaluation Protocol and Metric Details}
\label{app:calibration_protocol}

\paragraph{Evaluation sets.}
The main evaluation follows the COCO-UM protocol and uses
540 human-centric images from COCO val2017. We additionally
evaluate Depth$+$Pose and Pose$+$Seg on expanded
1,964-image COCO val2017 sets. All methods within each
condition setting use the same prompts, condition maps, and
evaluation image IDs.

ComSched uses 50 human-centric COCO train2017 images for
offline calibration. These calibration image IDs are
disjoint from both the 540-image and expanded evaluation
sets. Hyperparameters are selected on separate validation
splits and frozen before evaluation. The construction of the
fixed-weight reference trajectories and interaction profiles
is described in
Appendix~\ref{app:reference_field_details}.

\paragraph{Condition extraction and preprocessing.}
All source images are resized and center-cropped to
$512\times512$. Depth conditions are extracted using the
DPT-Hybrid MiDaS detector, pose conditions using the
body-pose component of OpenPose, and segmentation
conditions using a UperNet UniFormer model trained on the
150 ADE20K classes. Canny conditions are extracted using
thresholds 100 and 200. The same saved condition maps are
used across all applicable methods within each evaluation
setting. Each depth condition is independently min--max
normalized and stored as an 8-bit image. Representative extracted condition maps are shown
in Figure~\ref{fig:condition_extraction}.

\begin{table*}[t]
\centering
\small

\textbf{(a) Main comparison}

\begin{tabular}{lcccc}
\toprule
Method
& Depth$\downarrow$
& Pose AP$\uparrow$
& CLIP$\uparrow$
& FID$\downarrow$
\\
\midrule
Multi-Adapter
& 36.6674 & \underline{0.2871}
& \underline{26.5573} & 106.4653
\\
Uni-ControlNet
& 35.8575 & 0.1008
& 25.7416 & 104.3453
\\
AnyControl
& \textbf{33.5224} & 0.1420
& \textbf{26.7662} & 103.1692
\\
Multi-ControlNet
& 35.1365 & 0.2269
& 25.3343 & \underline{97.0557}
\\
MaxFusion
& 40.1988 & 0.1750
& 25.5597 & 99.9684
\\
Cross-ControlNet
& 36.0978 & 0.2813
& 25.1892 & 97.1056
\\
MixDiffusion
& 35.9512 & \textbf{0.3137}
& 24.9805 & 118.3280
\\
ComSched (Ours)
& \underline{33.6449} & 0.2383
& 25.2214 & \textbf{96.1629}
\\
\bottomrule
\end{tabular}

\medskip
\textbf{(b) Additional pose metrics}

\begin{tabular}{lccc}
\toprule
Method
& AP50$\uparrow$
& AP75$\uparrow$
& best OKS$\uparrow$
\\
\midrule
Multi-ControlNet
& 0.4972 & 0.1830 & 0.7430
\\
ComSched (Ours)
& \textbf{0.5121}
& \textbf{0.1895}
& \textbf{0.7500}
\\
\bottomrule
\end{tabular}

\caption{
Depth$+$Pose results on 540 evaluation images.
Panel (a) reports the main comparison across all methods.
Panel (b) provides additional pose metrics for fixed
Multi-ControlNet and ComSched.
}

\label{tab:app_depth_pose}
\end{table*}

\begin{table*}[t]
\centering
\small

\textbf{(a) Main comparison}

\begin{tabular}{lcccc}
\toprule
Method
& mIoU$\uparrow$
& Pose AP$\uparrow$
& CLIP$\uparrow$
& FID$\downarrow$
\\
\midrule
Multi-Adapter
& 0.1057 & \underline{0.2156}
& 23.5016 & 129.7681
\\
Uni-ControlNet
& 0.1114 & 0.0263
& 25.1877 & 109.0780
\\
AnyControl
& 0.1387 & 0.0634
& \textbf{25.7539} & 106.1783
\\
Multi-ControlNet
& \underline{0.1627} & 0.1291
& 25.2028 & 104.1185
\\
MaxFusion
& 0.1529 & 0.1210
& \underline{25.6908} & 103.8891
\\
Cross-ControlNet
& 0.1489 & \textbf{0.2412}
& 25.3937 & \textbf{102.6281}
\\
Cocktail (zero-HED)
& 0.0921 & 0.0277
& 23.7464 & 129.4597
\\
ComSched (Ours)
& \textbf{0.1691} & 0.1487
& 25.1522 & \underline{103.3184}
\\
\bottomrule
\end{tabular}

\medskip
\textbf{(b) Additional condition metrics}

\begin{tabular}{lcccc}
\toprule
Method
& FWIoU$\uparrow$
& AP50$\uparrow$
& AP75$\uparrow$
& best OKS$\uparrow$
\\
\midrule
Multi-ControlNet
& 0.4217 & 0.3366 & 0.0710 & 0.6319
\\
ComSched (Ours)
& \textbf{0.4363}
& \textbf{0.3738}
& \textbf{0.0866}
& \textbf{0.6529}
\\
\bottomrule
\end{tabular}

\caption{
Pose$+$Seg results on 540 evaluation images.
Panel (a) reports the main comparison across all methods.
Panel (b) provides additional segmentation and pose metrics
for fixed Multi-ControlNet and ComSched.
Cocktail uses its official three-condition checkpoint with
an all-zero HED input.
}
\label{tab:app_pose_seg}
\end{table*}

\paragraph{Depth fidelity.}
Generated images are processed using the same DPT-Hybrid
depth estimator. Depth RMSE is computed between the
resulting 8-bit depth map and the saved target condition on
the $[0,255]$ scale.

\paragraph{Pose fidelity.}
Generated images are processed using the same body-only
OpenPose detector. Pose AP, AP50, and AP75 are computed
using COCO-style OKS thresholds from $0.50$ to $0.95$.
We additionally report the best-matched OKS between the
target pose and the detected poses.

\paragraph{Segmentation fidelity.}
Generated images are segmented using the same UperNet
UniFormer model. mIoU and FWIoU are computed from the
integer ADE20K label maps; RGB segmentation visualizations
are used only for display.

\paragraph{Edge fidelity.}
Edge maps are extracted using the same Canny thresholds.
We report Edge F1, Edge SSIM, and Edge RMSE to measure
binary overlap, structural similarity, and pixel-level
discrepancy, respectively.

\paragraph{Text alignment and distributional quality.}
CLIP score is computed using OpenCLIP ViT-L/14 with the
OpenAI pretrained weights and is reported as cosine
similarity multiplied by 100. FID is computed using
InceptionV3 features with dimensionality 2,048. The same
reference image set is used for all methods within each
evaluation setting.

\subsection{Hyperparameter and Calibration-Size Sensitivity}
\label{app:hyperparameter_sensitivity}

We analyze the sensitivity of ComSched to the temporal
smoothness weight $\gamma$, the schedule bounds, and the
number of calibration examples $N_{\mathrm{cal}}$.
Experiments are conducted on a 32-image Depth$+$Pose
subset. Multi-ControlNet uses constant branch scales
$[0.7,0.7]$, and every ComSched variant preserves the same
mean scale for both branches.

Unless otherwise specified, the default setting uses
$\gamma=8$, bounds $[0.3,0.8]$, and
$N_{\mathrm{cal}}=50$. Each non-default row changes only
the component identified in the first column.

Table~\ref{tab:hyperparameter_sensitivity} shows that the
Depth RMSE improvement remains stable over the tested
smoothness weights. The schedule bounds control the amount
of temporal redistribution: narrower bounds generally yield
more conservative changes, while different bound ranges alter the trade-off between
depth and pose fidelity.

Reducing $N_{\mathrm{cal}}$ from 50 to 25 or 10 produces
nearly unchanged Depth RMSE gains. Pose AP varies more on
this small 32-image subset, whereas best OKS remains
comparable or improves. We use $N_{\mathrm{cal}}=50$ in the
main experiments to obtain a stable interaction estimate and
to maintain a common calibration protocol across condition
settings.

\subsection{Expanded-Set Robustness Evaluation}
\label{app:expanded_evaluation}

We further evaluate Multi-ControlNet and ComSched on
expanded 1,964-image COCO val2017 sets for Depth$+$Pose
and Pose$+$Seg. Results are reported in Table~\ref{tab:expanded_evaluation}. The calibration sets, mean-scale budgets,
and frozen hyperparameters remain unchanged from the
corresponding main experiments.

On Depth$+$Pose, ComSched reduces Depth RMSE by
$1.1374$ and increases Pose AP by $0.0034$. On
Pose$+$Seg, it increases mIoU by $0.0077$ and Pose AP by
$0.0145$, corresponding to a relative Pose AP improvement
of $14.73\%$. The FID improvement also persists in both
settings. These results show that the principal structural
gains are not restricted to the 540-image evaluation set.

\subsection{Full Metrics for Main Comparisons}
\label{app:full_main_metrics}

The full metric comparisons are reported in
Tables~\ref{tab:app_depth_pose},
\ref{tab:app_pose_seg}, and
\ref{tab:app_three_condition}. They report Depth RMSE
for depth fidelity, Pose AP for pose fidelity, and
mIoU for segmentation fidelity, together with CLIP
and FID. Additional
condition-specific metrics, including FWIoU, AP50, AP75,
and best-matched OKS, are reported for Multi-ControlNet and
ComSched to provide a more detailed comparison.

\begin{table*}[t]
\centering
\small

\textbf{(a) Main comparison}

\begin{tabular}{lccccc}
\toprule
Method
& Depth RMSE$\downarrow$
& mIoU$\uparrow$
& Pose AP$\uparrow$
& CLIP$\uparrow$
& FID$\downarrow$
\\
\midrule
Multi-Adapter
& 42.9805 & 0.1205 & 0.2069
& 22.7120 & 144.6495
\\
Uni-ControlNet
& 36.8967 & 0.1450 & 0.0874
& \underline{25.2237} & 105.1932
\\
AnyControl
& 36.4135 & 0.1624 & 0.1300
& \textbf{25.8805} & 104.2887
\\
Multi-ControlNet
& \underline{32.5225}
& \textbf{0.2096}
& \underline{0.2335}
& 25.1593
& \underline{96.2034}
\\
ComSched (Ours)
& \textbf{32.4148}
& \underline{0.2075}
& \textbf{0.2484}
& 25.0531
& \textbf{95.8127}
\\
\bottomrule
\end{tabular}

\medskip
\textbf{(b) Additional condition metrics}

\begin{tabular}{lcccc}
\toprule
Method
& FWIoU$\uparrow$
& AP50$\uparrow$
& AP75$\uparrow$
& best OKS$\uparrow$
\\
\midrule
Multi-ControlNet
& \textbf{0.5064}
& 0.4891
& 0.1849
& 0.7396
\\
ComSched (Ours)
& 0.5058
& \textbf{0.5172}
& \textbf{0.2069}
& \textbf{0.7508}
\\
\bottomrule
\end{tabular}

\caption{
Depth$+$Pose$+$Seg results on 540 evaluation images.
Panel (a) reports the main comparison across all methods.
Panel (b) provides additional segmentation and pose metrics
for fixed Multi-ControlNet and ComSched.
}
\label{tab:app_three_condition}
\end{table*}

\begin{table*}[!t]
\centering
\small
\setlength{\tabcolsep}{5pt}
\begin{tabular}{lllcc}
\toprule
Evaluation set
& Setting
& Metric
& Improvement
& 95\% CI
\\
\midrule
540 images
& Depth$+$Pose
& Depth RMSE
& $+1.4916$
& $[0.9946,\,2.0456]$
\\
&
& Pose AP
& $+0.0114$
& $[0.0018,\,0.0193]$
\\
&
& best OKS
& $+0.0070$
& $[0.0012,\,0.0130]$
\\
&
& CLIP
& $-0.1129$
& $[-0.2067,\,-0.0186]$
\\
\midrule
540 images
& Pose$+$Seg
& Seg mIoU
& $+0.0065$
& $[0.0025,\,0.0105]$
\\
&
& Seg FWIoU
& $+0.0145$
& $[0.0067,\,0.0228]$
\\
&
& Pose AP
& $+0.0197$
& $[0.0127,\,0.0267]$
\\
&
& best OKS
& $+0.0210$
& $[0.0140,\,0.0281]$
\\
&
& CLIP
& $-0.0506$
& $[-0.1645,\,0.0619]$
\\
\bottomrule
\end{tabular}
\caption{
Paired bootstrap results on the 540-image evaluation set.
Positive values indicate improvement by ComSched.
Pose AP uses dataset-level resampling and recomputation;
the remaining metrics use paired image-level resampling.
}
\label{tab:app_bootstrap}
\end{table*}

\begin{table*}[t]
\centering
\setlength{\tabcolsep}{5pt}
\begin{tabular}{lccccc}
\toprule
Setting
& \shortstack{Both\\improve}
& \shortstack{Structure\\only}
& \shortstack{Pose\\only}
& \shortstack{Both\\worsen}
& Tie \\
\midrule
Depth$+$Pose (fixed $[0.7,0.7]$)
& 189 (35.0\%)
& 147 (27.2\%)
& 116 (21.5\%)
& 86 (15.9\%)
& 2 (0.4\%) \\

Pose$+$Seg (fixed $[0.7,0.7]$)
& 205 (38.0\%)
& 114 (21.1\%)
& 134 (24.8\%)
& 81 (15.0\%)
& 6 (1.1\%) \\

Depth$+$Pose (matched $[0.9,0.9]$)
& 163 (30.2\%)
& 131 (24.3\%)
& 141 (26.1\%)
& 103 (19.1\%)
& 2 (0.4\%) \\

Pose$+$Seg (matched $[0.9,0.8]$)
& 165 (30.6\%)
& 125 (23.1\%)
& 142 (26.3\%)
& 104 (19.3\%)
& 4 (0.7\%) \\
\bottomrule
\end{tabular}
\caption{
Per-image joint-success and trade-off analysis over
540 paired images. Both improve/worsen indicates simultaneous
improvement/degradation in structural and pose adherence.
Structure only and Pose only indicate improvements in one
condition accompanied by degradation in the other.
Matched settings use the same branch-wise mean scales
for Fixed and ComSched.
}
\label{tab:joint_success}
\end{table*}

\begin{table}[!t]
\centering
\small
\setlength{\tabcolsep}{3.2pt}
\begin{tabular}{lccc}
\toprule
Strategy
& \shortstack{Depth\\RMSE$\downarrow$}
& \shortstack{Pose\\AP$\uparrow$}
& \shortstack{best\\OKS$\uparrow$}
\\
\midrule
Fixed $[0.7,0.7]$
& 35.62 & 0.210 & 0.734
\\
Uniform-$\kappa$
& 35.62 & 0.210 & 0.734
\\
Random Smooth
& 35.53 & \textbf{0.213} & 0.732
\\
Naive Early/Late
& 34.63 & 0.208 & \textbf{0.749}
\\
Real-$\kappa$ ComSched
& \textbf{33.57} & 0.210 & 0.740
\\
\bottomrule
\end{tabular}
\caption{
Scheduling-strategy ablation on a 64-image
Depth$+$Pose subset.
}
\label{tab:ablation_strategy}
\end{table}

\begin{table}[t]
\centering
\scriptsize
\setlength{\tabcolsep}{2pt}
\begin{tabular}{@{}lccc@{}}
\toprule
Metric & Static & ComSched &
\shortstack{Improvement\\{[95\% CI]}} \\
\midrule
Depth RMSE $\downarrow$
& 32.0004 & 31.6859
& \shortstack{$+0.3145$\\$[-0.0607,+0.6883]$} \\

Best OKS $\uparrow$
& 0.7607 & 0.7659
& \shortstack{$+0.0052$\\$[+0.0002,+0.0104]$} \\

Pose AP $\uparrow$
& 0.2540 & 0.2605
& $+0.0065$ \\

Pose AP50 $\uparrow$
& 0.5253 & 0.5467
& $+0.0214$ \\

Pose AP75 $\uparrow$
& 0.2155 & 0.2181
& $+0.0025$ \\
\bottomrule
\end{tabular}
\caption{
Depth$+$Pose comparison under matched branch-wise
mean scales $[0.9,0.9]$ over 540 images.
Positive improvements favor ComSched.
Paired confidence intervals are reported for
Depth RMSE and best OKS.
}
\label{tab:depth_strong_static}
\end{table}

\begin{figure*}[t]
\centering
\includegraphics[width=\textwidth]
{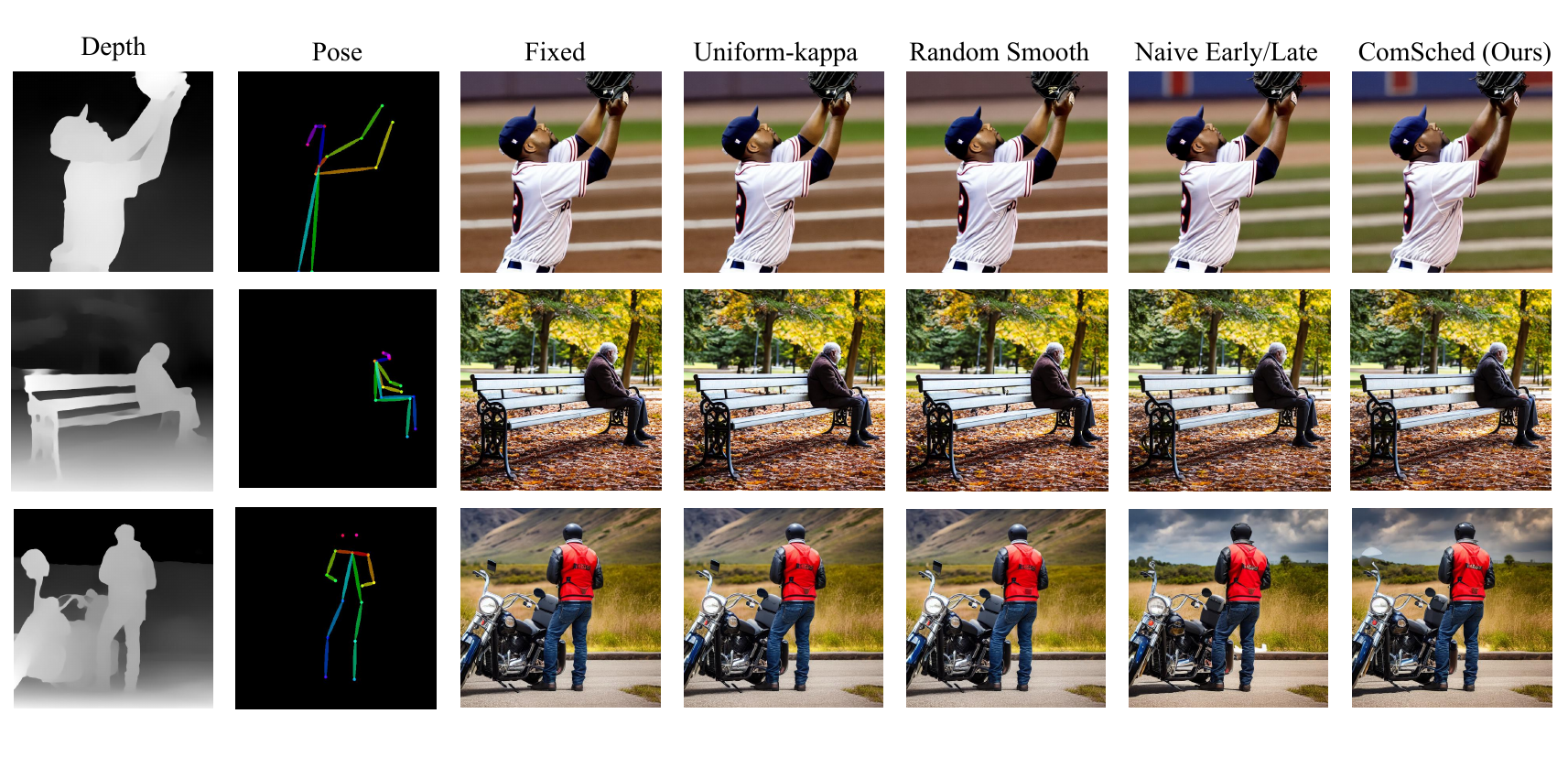}
\caption{
Qualitative comparison of scheduling strategies on
Depth$+$Pose. All methods use the same prompts, conditions,
random seeds, schedule bounds, and mean branch scales.
Fixed applies constant scales throughout denoising.
Uniform-$\kappa$ removes temporal variation from the
interaction profile. In this ablation, it yields the
same schedule as Fixed. Random Smooth
and Naive Early/Late introduce temporal variation without
using the measured interaction profile, whereas ComSched
constructs its schedule from the calibrated
timestep-dependent profile.
}
\label{fig:qualitative_schedule_ablation}
\end{figure*}

\subsection{Paired Bootstrap Analysis}
\label{app:bootstrap}

We perform paired bootstrap analysis using 10,000
resamples~\cite{efron1994introduction}. For per-image
metrics, the same image IDs are sampled with replacement
for Multi-ControlNet and ComSched in every replicate.
For COCO-style Pose AP, we instead re-aggregate the
detections corresponding to the sampled image IDs and
recompute the complete dataset-level evaluation in each
replicate.

Table~\ref{tab:app_bootstrap} reports absolute
improvements, where positive values always indicate an
improvement by ComSched. For lower-is-better metrics, the
improvement is Multi-ControlNet minus ComSched; for
higher-is-better metrics, it is ComSched minus
Multi-ControlNet.

On Depth$+$Pose, the confidence intervals for Depth RMSE,
Pose AP, and best OKS exclude zero. CLIP shows a small
negative change. On Pose$+$Seg, the intervals for both segmentation metrics,
Pose AP, and best OKS exclude zero, whereas the CLIP
interval includes zero.

The same principal gains persist on the expanded
1,964-image evaluations. On Depth$+$Pose, the absolute
improvements are $1.1374$ for Depth RMSE
($95\%$ CI $[0.8567,1.4234]$), $0.0034$ for Pose AP
($[0.00002,\,0.00803]$), and $0.0051$ for best OKS
($[0.0012,0.0089]$). On Pose$+$Seg, the improvements
are $0.0077$ for mIoU ($[0.0055,0.0099]$),
$0.0146$ for FWIoU ($[0.0105,0.0188]$), and
$0.0145$ for Pose AP ($[0.0096,0.0171]$).

For FID, we additionally perform paired dataset-level
bootstrap with 2,000 resamples. On FLUX.1-dev, the FID
improvement is $0.4303$ (95\% CI:
$[-0.9080,1.8214]$). The confidence interval includes
zero.

\begin{table}[t]
\centering
\small
\setlength{\tabcolsep}{2pt}
\begin{tabular}{@{}lccc@{}}
\toprule
Operating point
& Static
& ComSched
& \shortstack{$\Delta$ mIoU\\{[95\% CI]}} \\
\midrule
$[0.8,0.9]$
& 0.181724 & 0.183029
& \shortstack{$+0.001306$\\$[-0.003398,0.006052]$} \\

$[0.9,0.9]$
& 0.179534 & 0.182350
& \shortstack{$+0.002817$\\$[-0.000803,0.006415]$} \\

$[0.9,0.8]$
& 0.168121 & 0.170202
& \shortstack{$+0.002081$\\$[-0.001453,0.005659]$} \\
\bottomrule
\end{tabular}
\caption{
Segmentation results across three frozen
matched-mean operating points.
}
\label{tab:pareto_miou}
\end{table}

\begin{table}[t]
\centering
\small
\setlength{\tabcolsep}{2pt}
\begin{tabular}{@{}lccc@{}}
\toprule
Operating point
& Static
& ComSched
& \shortstack{$\Delta$ best OKS\\{[95\% CI]}} \\
\midrule
$[0.8,0.9]$
& 0.658512 & 0.661112
& \shortstack{$+0.002600$\\$[-0.003612,0.008165]$} \\

$[0.9,0.9]$
& 0.671058 & 0.681034
& \shortstack{$+0.009976$\\$[0.004083,0.016363]$} \\

$[0.9,0.8]$
& 0.674676 & 0.685384
& \shortstack{$+0.010708$\\$[0.005531,0.015962]$} \\
\bottomrule
\end{tabular}
\caption{
Pose results across three frozen
matched-mean operating points.
}
\label{tab:pareto_oks}
\end{table}

\begin{table*}[t]
\centering
\small
\setlength{\tabcolsep}{4pt}
\begin{tabular}{lcccccc}
\toprule
Method
& mIoU $\uparrow$
& FWIoU $\uparrow$
& Pose AP $\uparrow$
& AP50 $\uparrow$
& AP75 $\uparrow$
& Best OKS $\uparrow$ \\
\midrule

Piecewise
& 0.170321 & 0.437417 & 0.146664
& 0.362375 & 0.089597 & 0.649067 \\

Start/end
& 0.168994 & 0.433688 & 0.146700
& 0.372284 & 0.087661 & 0.645823 \\
\bottomrule
\end{tabular}
\caption{
Comparison with validation-tuned $\kappa$-free
temporal scheduling baselines on 540 Pose$+$Seg images.
}
\label{tab:kfree_results}
\end{table*}

\begin{table*}[t]
\centering
\small
\setlength{\tabcolsep}{4pt}
\begin{tabular}{lcc}
\toprule
Comparison
& $\Delta$ mIoU [95\% CI]
& $\Delta$ best OKS [95\% CI] \\
\midrule

ComSched -- Piecewise
& $-0.001052$ $[-0.002878,0.000788]$
& $+0.002465$ $[-0.002192,0.007418]$ \\

ComSched -- Start/end
& $+0.000275$ $[-0.001490,0.002038]$
& $+0.005709$ $[0.001478,0.010331]$ \\
\bottomrule
\end{tabular}
\caption{
Paired bootstrap comparison of validation-tuned
temporal scheduling strategies.
}
\label{tab:kfree_bootstrap}
\end{table*}

\begin{table*}[t]
\centering
\small
\setlength{\tabcolsep}{4pt}
\begin{tabular}{lcccccc}
\toprule
Method
& mIoU $\uparrow$
& FWIoU $\uparrow$
& Pose AP $\uparrow$
& AP50 $\uparrow$
& AP75 $\uparrow$
& Best OKS $\uparrow$ \\
\midrule
Fixed
& 0.169615 & 0.444267 & 0.122434
& 0.344746 & 0.049632 & 0.658316 \\

Real-$\kappa$
& 0.172938 & 0.433447 & 0.126364
& 0.315460 & 0.079693 & 0.673479 \\

Reversed-$\kappa$
& 0.152942 & 0.412845 & 0.101172
& 0.279732 & 0.056258 & 0.614123 \\

Permuted-$\kappa$
& 0.175492 & 0.438444 & 0.113751
& 0.338775 & 0.046740 & 0.655180 \\
\bottomrule
\end{tabular}
\caption{
Temporal-profile null controls on a 64-image
Pose$+$Seg subset.
}
\label{tab:kappa_null}
\end{table*}

\begin{table}[t]
\centering
\small
\setlength{\tabcolsep}{4pt}
\begin{tabular}{lcc}
\toprule
Comparison & Metric & Improvement [95\% CI] \\
\midrule
Real -- Fixed
& Best OKS
& \shortstack{$+0.015164$\\$[-0.003463, +0.034521]$} \\

Real -- Reversed
& Best OKS
& \shortstack{$+0.059356$\\$[+0.030603, +0.088092]$} \\

Real -- Permuted
& Best OKS
& \shortstack{$+0.018299$\\$[+0.003823, +0.033392]$} \\

Real -- Reversed
& mIoU
& \shortstack{$+0.019997$\\$[-0.001996, +0.039852]$} \\

Real -- Permuted
& mIoU
& \shortstack{$-0.002553$\\$[-0.013992, +0.007276]$} \\
\bottomrule
\end{tabular}
\caption{
Paired bootstrap results for temporal-profile
null controls.
}
\label{tab:kappa_null_bootstrap}
\end{table}

\subsection{Per-Image Joint-Success Analysis}
\label{app:joint_success}

We conduct a paired per-image analysis to examine whether
ComSched improves both active conditions on the same images.
For Depth$+$Pose, structural adherence is measured by Depth
RMSE, while Seg mIoU is used for Pose$+$Seg. Pose adherence
is measured by best OKS in both settings. Lower Depth RMSE
and higher Seg mIoU and best OKS indicate better adherence.
Each image is categorized into five mutually exclusive
outcomes: both improve, structure only, pose only, both
worsen, or tie. An exact zero difference in either metric
is counted as a tie. The resulting per-image counts are
reported in Table~\ref{tab:joint_success}.

Under the default fixed-scale comparison, both conditions
improve simultaneously on 189/540 Depth$+$Pose images
and 205/540 Pose$+$Seg images, compared with 86 and 81
images where both conditions worsen, respectively.
The same pattern is observed under the matched-mean
comparisons, with simultaneous improvements on 163 and
165 images, respectively. These results provide
per-image evidence of joint-control improvements while
also revealing the remaining trade-offs between conditions.

\subsection{User-Study Protocol and Complete Results}
\label{app:user_study}

We conduct a blind pairwise user study to assess whether the
structural differences produced by ComSched are perceptually
meaningful. The study contains comparisons from
Depth$+$Pose, Pose$+$Seg, and Depth$+$Pose$+$Seg,
covering fixed Multi-ControlNet and representative existing
multi-condition baselines.

Each participant completes 20 image-pair comparisons.
The two outputs are presented in randomized left--right
order, and all method identities are hidden. The prompt and
the corresponding condition maps are shown together with
each output pair. For every comparison, participants evaluate
three criteria: condition adherence, structure and
naturalness, and overall preference. For each criterion, they
may select the left output, the right output, or a tie.

We retain 24 valid participants, yielding 480 image-pair
comparisons. Because all three criteria are answered for every
pair, each criterion contains 480 judgments.
The aggregate W/T/L results are reported in Table 2 of the
main paper. ComSched obtains clear-choice win rates of
70.5\%, 70.6\%, and 71.5\% for condition adherence,
structure and naturalness, and overall preference,
respectively.

ComSched receives more wins than baseline wins under all
three criteria. For overall preference, it is selected in
$52.3\%$ of all comparisons and in $71.5\%$ of
non-tie comparisons.

\begin{table}[t]
\centering
\small
\setlength{\tabcolsep}{4pt}
\begin{tabular}{lcc}
\toprule
Metric & High-$\kappa$ & Low-$\kappa$ \\
\midrule
Seg mIoU $\uparrow$ & 0.165322 & 0.162234 \\
Seg FWIoU $\uparrow$ & 0.427107 & 0.417620 \\
Pose AP $\uparrow$ & 0.137492 & 0.119398 \\
Pose AP50 $\uparrow$ & 0.345891 & 0.310956 \\
Pose AP75 $\uparrow$ & 0.081304 & 0.069703 \\
Best OKS $\uparrow$ & 0.642080 & 0.622382 \\
\bottomrule
\end{tabular}
\caption{
Matched high- versus low-$\kappa$ intervention
results on Pose$+$Seg.
}
\label{tab:high_low_ps}
\end{table}

\begin{table}[t]
\centering
\small
\setlength{\tabcolsep}{2pt}
\begin{tabular}{@{}lccc@{}}
\toprule
Metric & High-$\kappa$ & Low-$\kappa$
& \shortstack{Improvement\\{[95\% CI]}} \\
\midrule
Depth RMSE $\downarrow$
& 34.419619 & 35.783441
& \shortstack{$+1.363822$\\$[0.988597,1.756281]$} \\

Best OKS $\uparrow$
& 0.742591 & 0.741326
& \shortstack{$+0.001265$\\$[-0.005252,0.007720]$} \\

Pose AP $\uparrow$
& 0.230893 & 0.223181
& $+0.007711$ \\
\bottomrule
\end{tabular}
\caption{
Matched high- versus low-$\kappa$ intervention
results on Depth$+$Pose.
}
\label{tab:high_low_dp}
\end{table}

\subsection{Scheduling-Strategy Ablation}
\label{app:scheduling_ablation}

We compare ComSched with alternative scheduling strategies
on a 64-image Depth$+$Pose subset. All variants use the
same inputs, frozen backbone, control branches, schedule
constraints, and mean branch scale of $0.7$.

Fixed applies constant scales throughout denoising.
Uniform-$\kappa$ replaces the measured interaction profile
with a constant value. Random Smooth uses a randomly
generated smooth schedule satisfying the same bounds and
mean-scale constraints. Naive Early/Late manually emphasizes
different branches during different denoising stages.
Real-$\kappa$ ComSched uses the measured
timestep-dependent interaction profile.

Table~\ref{tab:ablation_strategy} reports the
quantitative results, while
Figure~\ref{fig:qualitative_schedule_ablation}
provides the corresponding qualitative comparisons. Uniform-$\kappa$ closely matches the fixed output,
whereas ComSched produces more consistent improvements in
depth-defined scene structure while preserving the target
pose.

Under the tested initialization and solver configuration,
Uniform-$\kappa$ returns the fixed schedule. Random Smooth
provides only a small Depth RMSE improvement. Naive
Early/Late improves depth and best OKS but slightly reduces
Pose AP. Real-$\kappa$ ComSched produces the largest Depth
RMSE improvement while approximately preserving Pose AP.
Together, these comparisons suggest that the measured
interaction profile provides a favorable balance between
depth and pose adherence among the tested strategies.

\subsection{Matched-Mean Static and Multi-Operating-Point Comparisons}
\label{app:matched_static}

We further compare ComSched against validation-selected
static operating points under matched branch-wise mean
scales. The static operating points are selected using
separate validation splits and frozen before evaluation. For these matched-mean comparisons, all ComSched
schedules use bounds $[0.7,1.0]$ and $\gamma=8$.
We use block-coordinate SLSQP for Depth$+$Pose
and joint SLSQP for Pose$+$Seg.

For Depth$+$Pose, the selected strong static operating
point is $[0.9,0.9]$. As reported in
Table~\ref{tab:depth_strong_static}, ComSched achieves
a positive Depth RMSE improvement of $0.3145$, with
a 95\% confidence interval spanning zero. Pose best
OKS improves by $0.0052$, with its confidence interval
excluding zero.

For Pose$+$Seg, we additionally evaluate three non-dominated operating points identified through a separate validation sweep: the Seg-oriented point $[0.8,0.9]$, the balanced point $[0.9,0.9]$, and the pose-oriented point $[0.9,0.8]$. Each ComSched schedule
preserves the corresponding branch-wise means.
Tables~\ref{tab:pareto_miou} and
\ref{tab:pareto_oks} report the paired results.

Across the three Pose$+$Seg operating points,
segmentation mIoU remains statistically comparable
to the matched static baselines. Pose best OKS
improves significantly at the balanced and
pose-oriented points, while remaining statistically
comparable at the segmentation-oriented point.
These results show that the benefits of temporal
allocation persist across multiple
operating points.

\subsection{Validation-Tuned Temporal Scheduling Baselines}
\label{app:kfree_schedules}

We compare ComSched with two validation-tuned temporal
scheduling strategies: Piecewise and Start/end. All methods
use the same backbone, control branches, evaluation
images, and mean-scale constraints. Table~\ref{tab:kfree_results} reports the results of the two baselines, while Table~\ref{tab:kfree_bootstrap} presents paired comparisons with ComSched.

ComSched achieves higher best OKS than both Piecewise and Start/end, with statistically significant improvement over Start/end. Although Piecewise obtains slightly higher Seg mIoU, ComSched maintains comparable segmentation performance while achieving better pose alignment.

\subsection{Temporal-Profile Null Controls}
\label{app:kappa_null}

We further examine whether the temporal localization
of the interaction profile contributes to scheduling
performance. We construct two null controls from the
same calibrated $\kappa$ profile: Reversed-$\kappa$
reverses its timestep ordering, while Permuted-$\kappa$
randomly permutes its values. Both controls preserve
the original set of interaction values while changing
their temporal alignment.

The experiment uses a 64-image Pose$+$Seg subset.
All variants preserve the same branch-wise mean scales,
bounds, and smoothness weight. The four evaluated
variants are Fixed, Real-$\kappa$, Reversed-$\kappa$,
and Permuted-$\kappa$.

We perform paired bootstrap analysis over the same
64 image IDs. Table~\ref{tab:kappa_null} reports the
point estimates, while
Table~\ref{tab:kappa_null_bootstrap} reports the
paired-bootstrap differences and confidence intervals.

Real-$\kappa$ significantly improves best OKS over
both reversed and permuted profiles. The segmentation
differences remain statistically inconclusive. These
results indicate that the temporal localization of
the interaction profile contributes to pose consistency,
rather than merely introducing an arbitrary dynamic
schedule.

\subsection{Matched High- versus Low-$\kappa$ Interventions}
\label{app:high_low_kappa}

We directly test whether reducing co-activation at
high-interaction timesteps is more effective than
applying the same intervention at low-interaction
timesteps. Starting from the fixed branch scale of
$0.7$, we identify the 10 highest- and 10 lowest-
$\kappa$ timesteps. For the high-$\kappa$ intervention,
the scales at the 10 highest-$\kappa$ timesteps are
reduced to $0.6$, while those at the 10 lowest-$\kappa$
timesteps are increased to $0.8$. For the low-$\kappa$ intervention, we reverse
these assignments: the 10 lowest-$\kappa$ timesteps
are reduced to $0.6$, while the 10 highest-$\kappa$
timesteps are increased to $0.8$.

The high- and low-$\kappa$ interventions are matched
in branch-wise mean scales, coefficient multisets,
modified-step counts, $L_1/L_2$ displacement,
total variation, and squared smoothness. Thus,
the primary difference is the temporal location
of the intervention.

\paragraph{Pose$+$Seg.}

We first evaluate the matched intervention on
540 Pose$+$Seg images. Table~\ref{tab:high_low_ps}
reports the resulting condition-adherence metrics.

With 100,000 paired bootstrap resamples, suppressing
the high-$\kappa$ timesteps improves best OKS by
$0.019698$ ($95\%$ CI $[0.014009,0.025534]$).
Seg mIoU also has a positive improvement of
$0.003088$ ($95\%$ CI $[-0.000100,0.006141]$).

\paragraph{Depth$+$Pose.}

We further replicate the matched intervention on
Depth$+$Pose using 540 paired images.
Table~\ref{tab:high_low_dp} reports the results.

Targeting high-$\kappa$ timesteps significantly
reduces Depth RMSE on Depth$+$Pose, while pose
best OKS remains statistically comparable.

Across the two condition pairs, the matched
interventions show that the temporal ranking of
$\kappa$ identifies more effective intervention
locations, with the clearest adherence gains
depending on the active condition pair.

\subsection{Mechanism and Optimization Diagnostics}
\label{app:mechanism_diagnostics}

\paragraph{Trajectory-shift stability.}

We examine whether the interaction profile remains
stable when ComSched changes the denoising trajectory.
We re-estimate the finite-difference profiles along
both fixed and scheduled reference trajectories
using the same calibration set. Table~\ref{tab:trajectory_shift}
summarizes their agreement.

\begin{table}[t]
\centering
\small
\begin{tabular}{lc}
\toprule
Statistic & Value \\
\midrule
Pearson correlation & 0.999859 \\
Spearman correlation & 0.998271 \\
Relative $L_2$ difference & 0.030698 \\
Peak timestep (fixed / scheduled) & 49 / 49 \\
\bottomrule
\end{tabular}
\caption{
Stability of the aggregate interaction profile
under trajectory changes.
}
\label{tab:trajectory_shift}
\end{table}

\begin{table}[t]
\centering
\small
\begin{tabular}{lcc}
\toprule
Comparison & Pearson & Spearman \\
\midrule
$\kappa$ vs. normalized residual magnitude
& $-0.5223$ & $-0.7704$ \\

$\kappa$ vs. raw residual norm
& $-0.6240$ & $-0.9905$ \\
\bottomrule
\end{tabular}
\caption{
Correlation between the interaction profile and
the operational non-additivity residual.
}
\label{tab:residual_correlation}
\end{table}

The two profiles exhibit nearly identical temporal
rankings and peak locations, supporting the reuse
of the offline-calibrated interaction profile after
schedule application.

\paragraph{Operational non-additivity residual.}

We measure the non-additivity of the
implemented CFG-guided noise predictions at the
same latent state. Let $\epsilon_{\mathrm{joint}}$,
$\epsilon_i$, $\epsilon_j$, and $\epsilon_{\mathrm{base}}$
denote the joint, branch-isolated, and branch-free
predictions, respectively. We define the operational
residual as

\begin{equation}
r =
\epsilon_{\mathrm{joint}}
-\epsilon_{\mathrm{base}}
-(\epsilon_i-\epsilon_{\mathrm{base}})
-(\epsilon_j-\epsilon_{\mathrm{base}}).
\label{eq:operational_residual}
\end{equation}

Table~\ref{tab:residual_correlation} reports the
correlation between $\kappa$ and the measured
residual magnitude.

The residual analysis distinguishes the order-sensitive
interaction profile from the magnitude of the final
prediction residual. Accordingly, $\kappa$ is used
to characterize temporal cross-branch interaction,
while the effect of suppressing its high-valued
timesteps is examined through the matched intervention
experiments.

\paragraph{Solver and initialization sensitivity.}

We further audit the sensitivity of schedule
optimization to initialization and solver choice.
For each configuration, we use 10 feasible
initializations, including the fixed schedule and
smooth perturbed schedules. Table~\ref{tab:solver_audit}
summarizes the optimization results.

The real-$\kappa$ block-coordinate solver converges
to nearly identical schedules across the tested
initializations. Joint SLSQP exhibits substantially
greater initialization sensitivity. The uniform-$\kappa$
solution obtained from the fixed initialization is
also initialization-dependent. Since the frozen
Pose$+$Seg schedule uses joint SLSQP, these results
identify solver sensitivity as a limitation of the
current optimization procedure.

\paragraph{Antisymmetric and symmetric interaction proxies.}

Finally, we compare the temporal profiles obtained
from antisymmetric and symmetric cross-directional
responses. On the 50-image Pose$+$Seg calibration set,
their Pearson and Spearman correlations are
$0.999998$ and $0.999616$, respectively. After
quantile matching, the resulting schedules are
nearly identical, with an $L_2$ difference of
$1.69\times10^{-5}$ and a maximum absolute difference
of $1.22\times10^{-5}$.

This calibration-level analysis characterizes
the similarity of the two temporal profiles.
It does not constitute a full-generation comparison
between the corresponding scheduling strategies.

\subsection{Conflict Diagnostic Correlation}
\label{app:diagnostic_correlation}

We evaluate whether the calibrated interaction diagnostic
predicts when timestep-dependent scheduling is beneficial.
To make the six condition pairs directly comparable, all
pairs use a unified analysis configuration: fixed baseline
scales $[0.7,0.7]$, scheduled mean scales
$[0.7,0.7]$, bounds $[0.6,0.8]$, and
$\gamma=16$. They also use the same evaluation protocol,
the same disjoint COCO train2017 calibration set, 50 DDIM
steps, and classifier-free guidance scale $7.5$.

For each pair, structural gain is the mean signed relative
improvement of its two condition-specific fidelity metrics.
Edge uses Edge SSIM, Depth uses Depth RMSE, Seg uses mIoU,
and Pose uses Pose AP. For lower-is-better metrics, the sign
is reversed so that a positive value consistently denotes
improvement.

Across the six condition pairs, mean calibrated interaction
is strongly associated with average structural gain
(Pearson $r=0.9498$, two-sided permutation $p=0.0181$).
The rank-level association is more moderate
(Spearman $\rho=0.6571$). Depth$+$Seg is a
mixed-trade-off case, with improved depth fidelity but
slightly reduced segmentation fidelity.

This cross-pair association provides an aggregate
comparison across condition combinations, while
the matched high- versus low-$\kappa$ interventions
in Section~\ref{app:high_low_kappa} directly examine
the effect of temporal localization within individual
condition pairs.

\subsection{Four-Condition Scalability}
\label{app:four_condition}

We evaluate ComSched with four simultaneously active
branches on Canny$+$Depth$+$Pose$+$Seg. The evaluation
uses the same 540-image benchmark as the main experiments.
Multi-ControlNet applies a constant scale of $0.7$ to every
branch. ComSched preserves the same mean scale and uses
bounds $[0.5,0.8]$ with $\gamma=16$.

Table~\ref{tab:four_condition} reports the
quantitative results of the four-condition experiment. Relative to Multi-ControlNet, ComSched improves Edge SSIM,
CLIP, and FID, while Depth RMSE, mIoU, and Pose AP exhibit
small trade-offs. Overall, the four-condition experiment
shows that the pairwise scheduling formulation remains
applicable with four simultaneously active branches, although
it does not improve every individual condition metric.

The current scheduling objective explicitly models
pairwise interactions among active branches.
Higher-order interactions involving three or more
branches are not separately parameterized in the
objective. The four-condition experiment therefore
demonstrates the applicability of pairwise scheduling
to multiple simultaneously active branches, while
leaving explicit higher-order interaction modeling
for future investigation.

\begin{table*}[t]
\centering
\small
\setlength{\tabcolsep}{5pt}
\begin{tabular}{lccc}
\toprule
Profile / Solver
& Runs
& Objective range
& Maximum schedule difference \\
\midrule
Real-$\kappa$ / Block-coordinate
& 10 & $1.13\times10^{-9}$ & $7.84\times10^{-6}$ \\

Real-$\kappa$ / Joint SLSQP
& 10 & 76.3471 & 0.5 \\

Uniform-$\kappa$ / Block-coordinate
& 10 & 85.0944 & 0.5 \\

Uniform-$\kappa$ / Joint SLSQP
& 10 & 85.0951 & 0.5 \\
\bottomrule
\end{tabular}
\caption{
Optimization sensitivity to initialization and solver
choice on the Pose$+$Seg configuration.
}
\label{tab:solver_audit}
\end{table*}

\subsection{Cross-Architecture Evaluation on FLUX and SDXL}
\label{app:flux_transfer}

\paragraph{FLUX.1-dev.}

We expand the FLUX.1-dev evaluation to 540 images
using independent Depth and Canny ControlNet branches.
The evaluation images are strictly disjoint from both
the original 200-image evaluation set and the
16-image calibration set. Fixed and ComSched use
matched branch-wise mean scales of $[0.6,0.6]$,
with 28 inference steps, guidance scale 3.5,
and generation seed 42. The interaction profile
and schedule are reconstructed for the FLUX
flow-matching trajectory.

Table~\ref{tab:flux_full540} reports the full results
and paired confidence intervals.

ComSched significantly improves Depth RMSE and
Edge F1 on FLUX.1-dev. The remaining edge metrics
and CLIP exhibit different trade-offs, while FID
shows a favorable point estimate. These results
demonstrate the applicability of ComSched to a
transformer-based flow-matching backbone.

\paragraph{SDXL 1.0.}

We additionally evaluate ComSched on SDXL 1.0
using independent Depth and OpenPose ControlNet
branches at a resolution of $1024\times1024$.
The evaluation contains 540 strictly paired images
and is disjoint from the archived calibration set.
Both methods use matched branch-wise mean scales
of $[1.0,1.0]$, 30 Euler ancestral steps,
guidance scale 7.5, and seed 12345.

Table~\ref{tab:sdxl_full540} summarizes the results.

On SDXL 1.0, Pose AP, AP50, AP75, best OKS,
and CLIP show favorable point estimates.
Depth RMSE exhibits a small unfavorable point
change. The paired confidence intervals for
Depth RMSE, best OKS, and CLIP include zero. Overall, the results demonstrate
the applicability of ComSched to SDXL while
highlighting architecture-dependent trade-offs.

\begin{table*}[t]
\centering
\small
\setlength{\tabcolsep}{4.5pt}
\begin{tabular}{@{}lcccccc@{}}
\toprule
Method
& \shortstack{Edge\\SSIM$\uparrow$}
& \shortstack{Depth\\RMSE$\downarrow$}
& mIoU$\uparrow$
& \shortstack{Pose\\AP$\uparrow$}
& CLIP$\uparrow$
& FID$\downarrow$
\\
\midrule
Multi-ControlNet
& 0.3963
& \textbf{28.71}
& \textbf{0.2446}
& \textbf{0.3182}
& 25.18
& 88.87
\\
ComSched (Ours)
& \textbf{0.3984}
& 28.87
& 0.2435
& 0.3141
& \textbf{25.19}
& \textbf{88.22}
\\
\bottomrule
\end{tabular}
\caption{
Canny$+$Depth$+$Pose$+$Seg results on the
540-image evaluation set. ComSched preserves the same mean
scale of $0.7$ for every active branch as fixed
Multi-ControlNet.
}
\label{tab:four_condition}
\end{table*}

\begin{table*}[t]
\centering
\small
\setlength{\tabcolsep}{4pt}
\begin{tabular}{lcccc}
\toprule
Metric
& Fixed
& ComSched
& Improvement
& 95\% CI \\
\midrule
Edge SSIM $\uparrow$
& 0.369406 & 0.364765
& $-0.004641$
& $[-0.006302,-0.002933]$ \\

Edge RMSE $\downarrow$
& 108.022106 & 109.642583
& $-1.620477$
& $[-1.816074,-1.423127]$ \\

Edge F1 $\uparrow$
& 0.203565 & 0.217145
& $+0.013580$
& $[0.012420,0.014767]$ \\

Depth RMSE $\downarrow$
& 35.252709 & 33.999641
& $+1.253068$
& $[0.479302,2.062545]$ \\

CLIP $\uparrow$
& 24.786373 & 24.641319
& $-0.145054$
& $[-0.266490,-0.024371]$ \\

FID $\downarrow$
& 83.961704 & 83.531420
& $+0.430284$
& $[-0.907999,1.821389]$ \\
\bottomrule
\end{tabular}
\caption{
Cross-architecture evaluation on FLUX.1-dev
using 540 strictly disjoint images.
For lower-is-better metrics, improvement is
Fixed minus ComSched; for higher-is-better metrics,
it is ComSched minus Fixed. FID confidence intervals
are obtained using dataset-level paired bootstrap.
}
\label{tab:flux_full540}
\end{table*}

\begin{table*}[t]
\centering
\small
\setlength{\tabcolsep}{4pt}
\begin{tabular}{lcccc}
\toprule
Metric
& Fixed
& ComSched
& Improvement
& 95\% CI \\
\midrule
Depth RMSE $\downarrow$
& 35.181304 & 35.575150
& $-0.393846$
& $[-1.060766,0.270641]$ \\

Pose AP $\uparrow$
& 0.242781 & 0.250680
& $+0.007900$
& -- \\

Pose AP50 $\uparrow$
& 0.508981 & 0.515351
& $+0.006370$
& -- \\

Pose AP75 $\uparrow$
& 0.199190 & 0.204902
& $+0.005712$
& -- \\

Best OKS $\uparrow$
& 0.734528 & 0.742627
& $+0.008099$
& $[-0.000429,0.016507]$ \\

CLIP $\uparrow$
& 25.496732 & 25.577129
& $+0.080396$
& $[-0.039902,0.202143]$ \\
\bottomrule
\end{tabular}
\caption{
Cross-architecture evaluation on SDXL 1.0
using 540 paired Depth$+$Pose images.
}
\label{tab:sdxl_full540}
\end{table*}

\section{Additional Qualitative Results}
\label{app:additional_qualitative}

We provide additional qualitative results for the scheduling
ablation and the SD v1.5 Depth$+$Pose, Pose$+$Seg, and
Depth$+$Pose$+$Seg settings. All methods within each
comparison use the same prompts and condition maps.
ComSched preserves the mean scale of every active branch
and only redistributes branch strength across denoising
timesteps.

\begin{figure*}[t]
\centering
\includegraphics[width=\textwidth]
{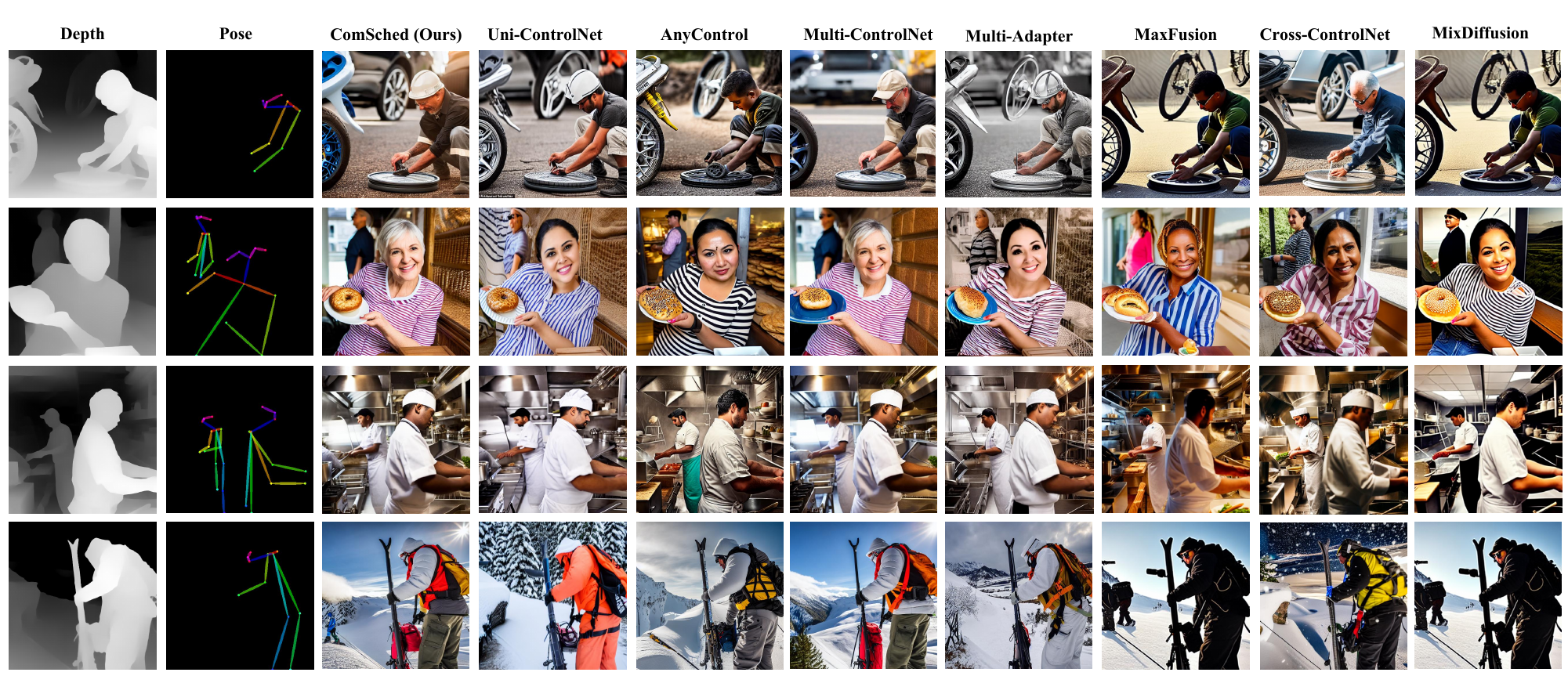}
\caption{
Additional qualitative comparisons on Depth$+$Pose.
Each row uses the same prompt, depth condition, and pose
condition across methods. Multi-ControlNet applies fixed
branch scales, whereas ComSched preserves
the same mean scales while redistributing them across
denoising timesteps. The examples illustrate differences in
joint pose and scene-geometry adherence under identical
conditioning inputs.
}
\label{fig:app_qualitative_main}
\end{figure*}

\paragraph{Depth$+$Pose.}
Figure~\ref{fig:app_qualitative_main} compares joint depth
and pose adherence across methods. ComSched generally
preserves the global image appearance while more
consistently maintaining the target body configuration and
depth-defined scene geometry than fixed Multi-ControlNet.
The comparison also illustrates that satisfying either depth
or pose alone does not necessarily produce balanced joint
conditioning.

\begin{figure*}[t]
\centering
\includegraphics[width=\textwidth]
{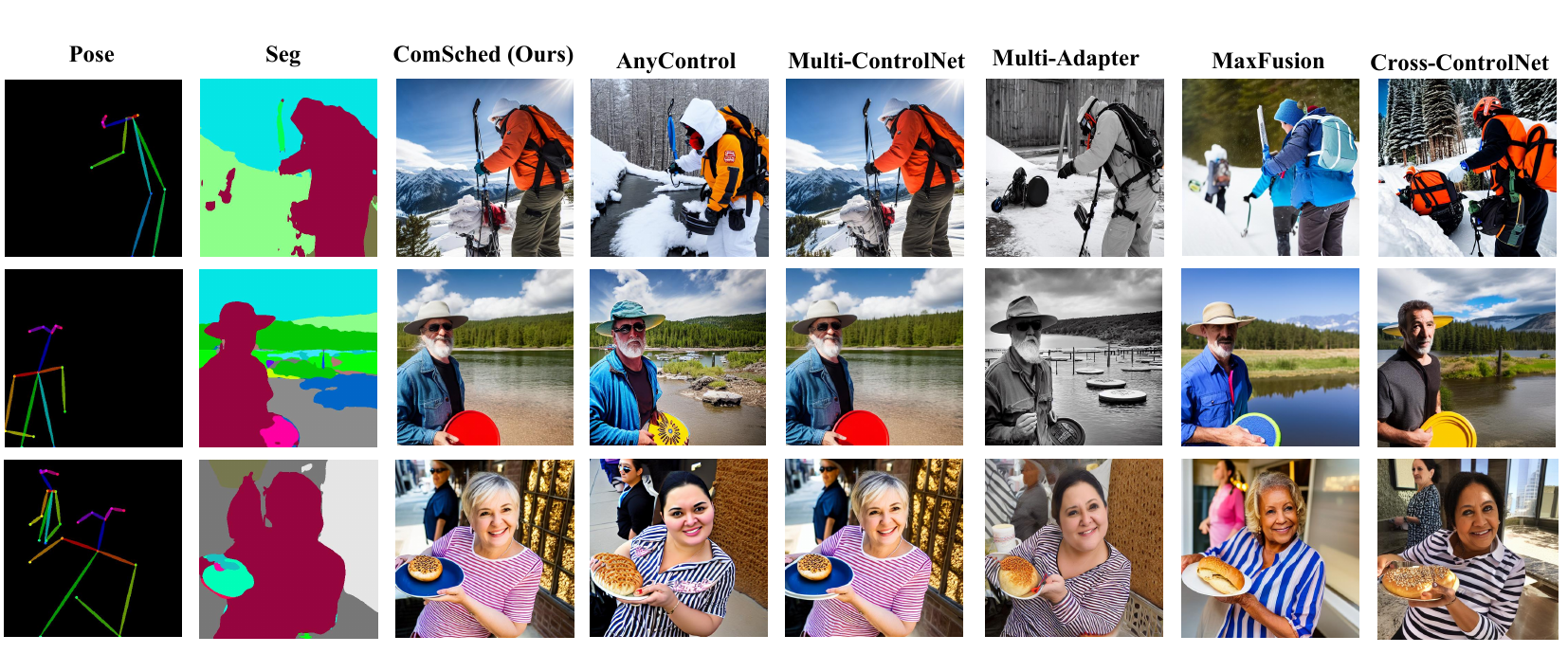}
\caption{
Additional qualitative comparisons on Pose$+$Seg.
Each row shares the same prompt, pose condition, and
segmentation condition across methods. Fixed
Multi-ControlNet and ComSched use the same mean branch
scales. The comparisons show how different
multi-condition methods balance pose structure and semantic
region adherence.
}
\label{fig:app_qualitative_pose_seg}
\end{figure*}

\paragraph{Pose$+$Seg.}
Figure~\ref{fig:app_qualitative_pose_seg} illustrates the
trade-off between articulated pose structure and semantic
region adherence. ComSched more consistently places the
target pose within the intended semantic regions, whereas
several compared methods satisfy one condition at the
expense of the other. This trend agrees with the simultaneous
mIoU and Pose AP improvements in the quantitative results.

\begin{figure*}[t]
\centering
\includegraphics[width=\textwidth]
{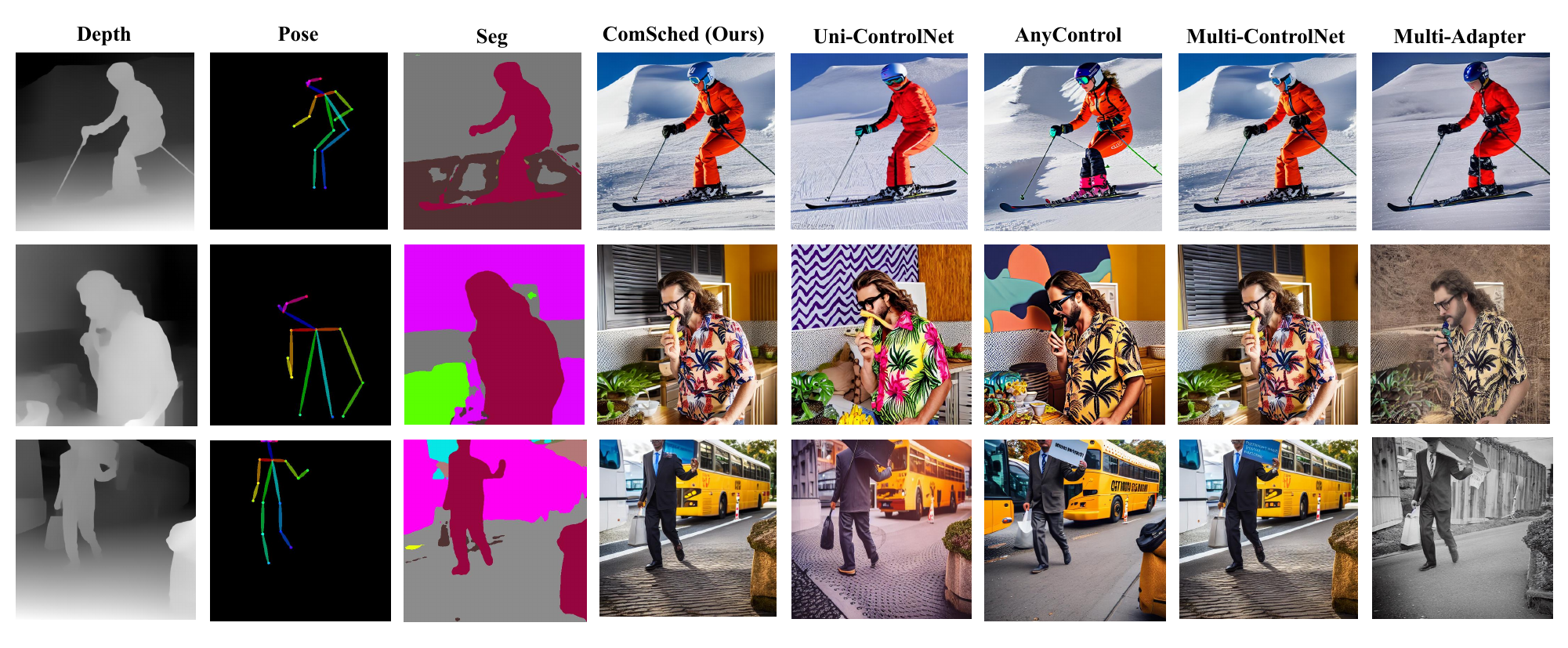}
\caption{
Qualitative comparisons with three simultaneously active
conditions: Depth$+$Pose$+$Seg. Each row uses the same
prompt and three spatial conditions across methods.
Multi-ControlNet applies constant scales, while ComSched preserves the same mean
scale for every branch and applies the precomputed
timestep-dependent schedule.
}
\label{fig:app_qualitative_three_condition}
\end{figure*}

\paragraph{Depth$+$Pose$+$Seg.}
Figure~\ref{fig:app_qualitative_three_condition} examines
generation with three simultaneously active spatial
conditions. ComSched maintains the depth layout, body pose,
and semantic partition jointly, with its differences from
fixed Multi-ControlNet concentrated mainly in local
structural details. These examples support the extension of
the pairwise scheduling objective to more than two active
branches.

\end{document}